\documentclass[sigconf,nonacm]{acmart}
\setcopyright{none}
\acmDOI{}
\acmISBN{}
\hypersetup{keeppdfinfo}
\usepackage{balance}
\usepackage{tikz}
\usepackage{algorithm}
\usepackage{algorithmic}
\usepackage{colortbl}
\title[Uncertainty-Guided Cross-Source Acquisition]{When Should LLM Reasoning Consult Another Model? Uncertainty-Guided Cross-Source Response Acquisition}
\subtitle{Accepted to the Findings of AAMAS 2027}
\author{Minghua Liu}
\email{liuminghua@ios.ac.cn}
\affiliation{%
  \institution{University of the Chinese Academy of Sciences}
  \city{Beijing}
  \country{China}}
\affiliation{%
  \institution{Institute of Software, Chinese Academy of Sciences}
  \city{Beijing}
  \country{China}}
\author{Zichuan Lin}
\email{linzichuan24s@ict.ac.cn}
\affiliation{%
  \institution{University of the Chinese Academy of Sciences}
  \city{Beijing}
  \country{China}}
\affiliation{%
  \institution{Institute of Computing Technology, Chinese Academy of Sciences}
  \city{Beijing}
  \country{China}}

\begin{abstract}
When language models disagree, should a system resample its target or consult another model? Uncertainty-Guided Cross-Source Response Acquisition (UCRA) stops if all initial answers are valid and agree after normalization. Otherwise it queries a designated second helper once. It selects the answer with the greatest support across models. Each model's answer distribution receives a weight based on reliability and correctness correlations estimated on development data. Starting from the same two target samples and one first-helper response, we compare consulting the second helper with spending a similar budget on further target samples. Across five benchmarks and five open target models, UCRA achieves 84.22\% macro accuracy, gaining 2.37 percentage points (95\% CI $[1.21,3.68]$) at 1.04\% higher mean parameter-scaled token cost. Stopping saves 13.75\% of this cost relative to always calling the second helper, with identical predictions under the fitted weights. Against fixed Phi-4 from scratch, the difference is 0.93 points (95\% CI $[-0.49,2.55]$).
\end{abstract}
\keywords{reasoning under uncertainty; adaptive test-time computation; large language models; correlated evidence; multi-agent systems}
\ccsdesc[500]{Computing methodologies~Artificial intelligence}

\begin{document}
\maketitle

\section{Introduction}
A target language model answers $A$ twice. A second model, the first helper, answers $B$. Two of the three responses favor $A$, yet each model supports a different answer. Should the system spend its next call on the target or ask a third model?

\begin{figure*}[t]
\centering
\includegraphics[width=\textwidth]{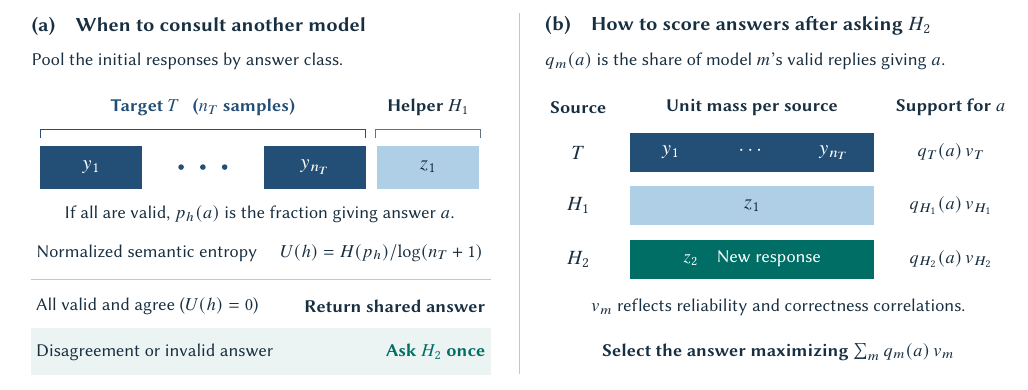}
\caption{UCRA counts responses to decide when to consult (a) and groups them by model to select an answer (b). The target sample count $n_T$ is fixed before inference. For $n_T=2$, thresholding $U(h)$ at 0.5 detects any disagreement among valid answers. Table~\ref{tab:warm-start} varies $n_T$ while retaining the agreement rule. Only models with valid answers contribute. UCRA scores competing answers by Eq.~\ref{eq:source-support} and returns a sole valid answer directly.}
\Description{Initial target samples and the first helper's answer contribute equally to the distribution of answer classes. Valid unanimity stops acquisition. Otherwise the second helper answers once. All valid answers enter the final score, with one normalized distribution per model weighted by reliability and correctness correlations.}
\label{fig:method}
\end{figure*}

\paragraph{How UCRA answers.}
Our policy, \emph{Uncertainty-Guided Cross-Source Response Acquisition} (UCRA), counts evidence in two ways (Figure~\ref{fig:method}). To decide whether to ask for another response, it counts how often each answer appears across the initial calls. To select the final answer after consultation, it first groups responses by model. Repeated samples refine a model's answer distribution. Consulting another model adds a new distribution.

The target and first helper answer independently. If all initial answers are valid and agree after normalization, UCRA returns their shared answer. Otherwise it asks a designated second helper once. In the opening example, if that helper also answers $B$, the four responses split evenly. UCRA gives $A$ the support of the target and $B$ the support of both helpers, weighted by model reliability and correctness correlations.

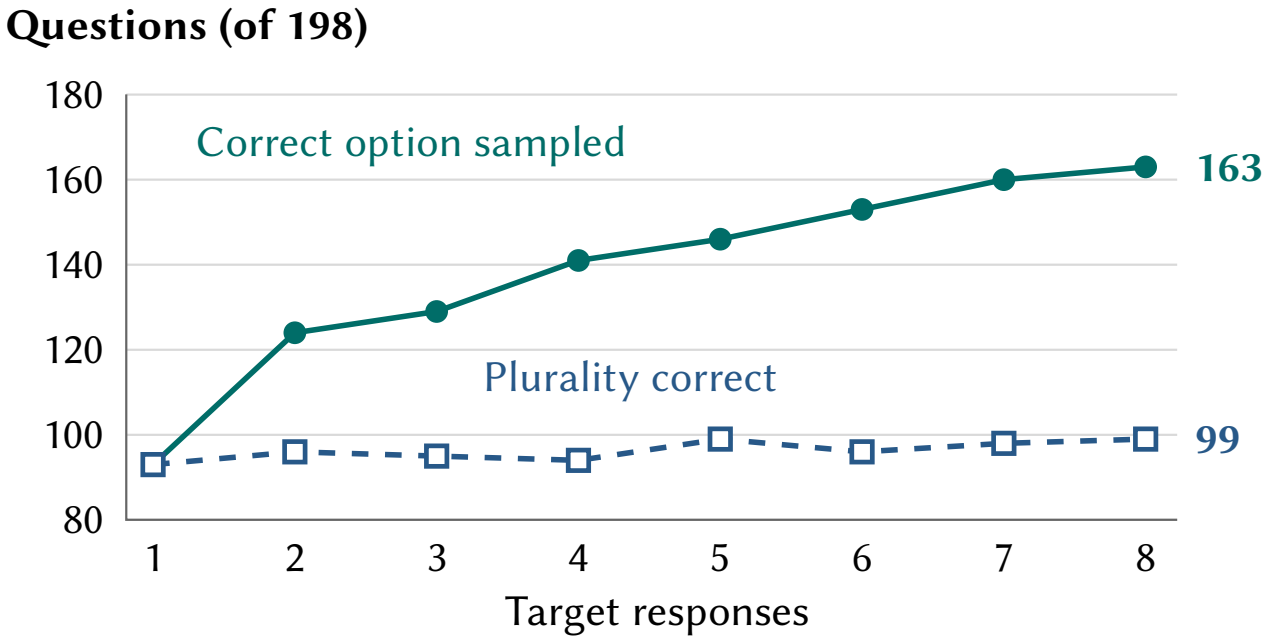
\begin{figure}[t]
\centering
\resizebox{\columnwidth}{!}{\begin{tikzpicture}[x=1cm,y=1cm,every node/.style={font=\sffamily\small,inner sep=1pt}]
\definecolor{coverageink}{HTML}{006D68}
\definecolor{pluralityink}{HTML}{275888}
\node[anchor=west,font=\sffamily\bfseries\small] at (.04,3.75) {Questions (of 198)};
\foreach \k in {80,100,120,140,160,180}{
 \draw[black!15] (.85, .63+.027*\k-2.16)--(7.52,.63+.027*\k-2.16);
 \node[anchor=east] at (.75,.63+.027*\k-2.16) {\k};}
\draw[black!60] (.85,3.33)--(.85,.63)--(7.52,.63);
\foreach \k in {1,...,8}{\node at (.12+.9*\k,.39) {\k};}
\node at (4.22,.02) {Target responses};
\begin{scope}[shift={(.12,-1.53)},x=.90cm,y=.027cm]
\draw[coverageink,line width=1pt] plot coordinates {(1,93)(2,124)(3,129)(4,141)(5,146)(6,153)(7,160)(8,163)};
\draw[pluralityink,dashed,line width=1pt] plot coordinates {(1,93)(2,96)(3,95)(4,94)(5,99)(6,96)(7,98)(8,99)};
\foreach \x/\y in {1/93,2/124,3/129,4/141,5/146,6/153,7/160,8/163}{\fill[coverageink] (\x,\y) circle(2.05pt);}
\foreach \x/\y in {1/93,2/96,3/95,4/94,5/99,6/96,7/98,8/99}{\draw[pluralityink,line width=.85pt,fill=white] (\x,\y) ++(-1.85pt,-1.85pt) rectangle ++(3.7pt,3.7pt);}
\end{scope}
\node[text=coverageink,anchor=west] at (1.25,3.00) {Correct option sampled};
\node[text=pluralityink,anchor=west] at (3.07,1.51) {Plurality correct};
\node[text=coverageink,anchor=west,font=\sffamily\bfseries\small] at (7.59,2.87) {163};
\node[text=pluralityink,anchor=west,font=\sffamily\bfseries\small] at (7.59,1.14) {99};
\end{tikzpicture}}
\caption{Sampling a correct answer and selecting it on GPQA Diamond. For each prefix of one fixed rollout order, we count the questions for which DeepSeek-R1-Distill-Qwen-7B samples the correct option at least once or selects it by plurality. Ties favor the first observed option.}
\Description{Across eight responses, coverage grows from 93 to 163 of 198 questions. Plurality starts at 93 and ends at 99, leaving a gap of 64 questions.}
\label{fig:rollout-coverage}
\end{figure}

\paragraph{Why more samples may fall short.}
Self-consistency aggregates reasoning paths to select an answer~\cite{Wang2023SelfConsistency}. On GPQA Diamond, the correct option appears at least once for 163 of 198 questions after eight samples, but plurality selects it on only 99 (Figure~\ref{fig:rollout-coverage}). On 64 questions the correct answer is already available and still loses the vote. Repeated responses can reinforce a single model's error. Another model may challenge that error or share the same blind spot~\cite{Kim2025CorrelatedErrors,Hamidieh2026CrossModelDisagreement}.

\paragraph{When to ask and how to count.}
Adaptive sampling uses agreement to decide when to stop~\cite{Aggarwal2023AdaptiveConsistency,Li2024ESC}. UCRA measures disagreement with semantic entropy after grouping equivalent answers~\cite{Kuhn2023Semantic,Farquhar2024SemanticEntropy}. Our main configuration uses two target samples, the minimum that exposes disagreement within the target. If the target answers $A$ and $B$ and the first helper answers $A$, the two-to-one split still triggers a call. This time the target divides its support equally between $A$ and $B$.

\paragraph{How we test the choice of source.}
Our offline control uses the same initial answers, stopping rule and scorer as UCRA. On disagreement or invalid input it spends a comparable budget on further target samples. Since Phi-4 serves as second helper for four of five targets, we also test spending the full budget on Phi-4 from the start.

\paragraph{Contributions.}
\begin{enumerate}
\item \textbf{A policy that retains source identity.} UCRA uses agreement to decide when to acquire a response and model-level reliability and dependence to combine the answers. On the same responses, it gains 1.84 points over voting by completion.
\item \textbf{A paired test of the next evidence source.} Across five benchmarks and five target models, consulting the helper gains 2.37 percentage points in macro accuracy over target continuation at 1.04\% higher mean proxy cost. The interval against fixed Phi-4 from scratch spans zero.
\item \textbf{An explanation of when another call matters.} We distinguish two kinds of two-to-one split. The largest observed gain occurs when all three answers differ. We derive and verify a condition under which a helper cannot overturn unanimity, explaining the observed 13.75\% saving over always calling it.
\end{enumerate}

\section{Related Work}
\paragraph{Uncertainty from sampled reasoning.}
Predictive uncertainty has long been studied through calibrated confidence and ensembles~\cite{Guo2017Calibration,Lakshminarayanan2017DeepEnsembles}, while selective prediction uses confidence to decide when a model should abstain~\cite{Geifman2019SelectiveNet}. In language-model reasoning, self-consistency selects an answer by aggregating sampled paths~\cite{Wang2023SelfConsistency}. Semantic entropy instead groups meaning-equivalent generations before quantifying disagreement, making uncertainty less sensitive to surface variation~\cite{Kuhn2023Semantic,Farquhar2024SemanticEntropy}. Equivalence classes can miss logical implications and incompatibilities between distinct answers~\cite{Dong2026LogicalGraphs}. Confidence, answer stability, entropy, and response likelihood have also been used to stop sampling or allocate test-time computation~\cite{Aggarwal2023AdaptiveConsistency,Li2024ESC,Fu2025CertaIndex,Taubenfeld2025CISC,Snell2025ComputeOptimal,Shi2025Dilution}. Recent controllers learn stop/sample actions with reinforcement learning or branch at uncertain intermediate tokens~\cite{Dai2026RLAdaptiveSampling,Li2026EntropyGatedBranching}. These methods adapt computation within one model. We keep the stopping rule fixed and compare the sources of subsequent responses.

\paragraph{Escalation and cross-model disagreement.}
Model cascades and routers trade quality against cost by escalating inputs or selecting among models~\cite{Ramirez2024UncertaintyTwoTier,Dekoninck2025RoutingCascading,Huang2026RLCascadeRouter}. A recent survey organizes these methods by when and how routing occurs~\cite{VarangotReille2025RoutingSurvey}. A related line allocates a shared test-time budget across queries~\cite{Feng2026BlendASC,Nguyen2026UAB}. Cross-model disagreement has been used for risk ranking and abstention, while recent collaborative and ensemble semantic-entropy formulations combine within-model dispersion with between-model disagreement~\cite{Hamidieh2026CrossModelDisagreement,Sun2026CollaborativeEntropy,Wei2026EnsembleSemanticEntropy}. Budgeted ensemble selection likewise values complementary models, and uncertainty-aware fusion combines model-specific confidence with accuracy~\cite{Turkmen2026EnsembleSelection,Dey2025UncertaintyFusion}. We hold the initial responses from the target and first helper fixed and vary the source of the next response.

\paragraph{Multi-model reasoning.}
Multi-agent debate lets models exchange critiques and revise their reasoning, while ensemble methods combine outputs from multiple language models~\cite{Du2024MultiAgentDebate,Agrawal2025MultiLLM}. Broader orchestration systems can allocate stronger models across many evolutionary stages~\cite{Maheswaran2026SqueezeEvolve}. In UCRA the models respond independently to the original question. A controller observes their answers, requests at most one additional response and groups the evidence by source. This setting isolates the contribution of a new source without introducing communication or revision between models.

\section{Choosing the Next Source}\label{sec:problem}
An observation has value when it changes a decision for the better~\cite{Berger1985DecisionTheory,Blackwell1953Comparison}. To assess the value of a helper response, we compare two uses of the same budget and report accuracy and cost separately.

\paragraph{A common decision state.} For question $x$, we draw $n_T$ responses from the target $T$ and one from the first helper $H_1$. This gives the initial history, or \emph{warm state},
\[h=((T,y_1),\ldots,(T,y_{n_T}),(H_1,z_1)).\]
We set $n_T=2$ for the main comparison and vary it in Section~\ref{sec:result-robustness}. Each response maps to an answer class or an invalid value. We fix model identities, including the second helper $H_2$, prompts and decoding settings before evaluation. Only the evaluation uses the gold answer.

\paragraph{Offline comparison.} We label UCRA as \textsc{helper} and the control as \textsc{target}. Both stop on valid unanimity. Otherwise UCRA obtains one response from $H_2$, while the control allocates the extra budget to $T$. For replay $i$ under policy $a$, let $Y_i(a)$ indicate whether the final answer is correct and let $C_i(a)$ include the cost of all calls, including the warm start. Our two contrasts are
\begin{equation}
\begin{aligned}
\Delta_{\mathrm{acc}}&=\mathbb E_i[Y_i(\textsc{helper})-Y_i(\textsc{target})],\\
\Delta_C&=\mathbb E_i[C_i(\textsc{helper})-C_i(\textsc{target})].
\end{aligned}
\label{eq:action-contrast}
\end{equation}
Here $\mathbb E_i$ first averages over rollout orders and questions within a dataset--target pair, then assigns each of the 25 pairs equal weight. Both contrasts include questions on which the two policies stop with the same answer. We report differences conditional on a particular disagreement pattern separately in Section~\ref{sec:result-source-value}.

We estimate the target budget using response lengths on development data and model parameter counts. This matches expected spending approximately. The two policies can consume different numbers of responses and different numbers of tokens on an individual question.

\paragraph{Semantic Agreement and Uncertainty.}
When all $n=n_T+1$ responses are valid, let $n_a$ count responses in semantic class $a$ and $p_h(a)=n_a/n$. We normalize the empirical entropy~\cite{Shannon1948Communication,CoverThomas2005Information} by the maximum for $n$ responses,
\begin{equation}
H(p_h)=-\sum_a p_h(a)\log p_h(a),
\qquad U(h)=H(p_h)/\log n.
\label{eq:entropy}
\end{equation}
This semantic entropy~\cite{Kuhn2023Semantic,Farquhar2024SemanticEntropy} pools responses across sources. Let $q_T$ and $q_{H_1}$ denote their empirical answer distributions. For $n_T=2$, $p_h=(2q_T+q_{H_1})/3$. The mixture identity~\cite{Lin1991Divergence} gives
\begin{equation}
 H(p_h)=\tfrac23 H(q_T)+\tfrac13 H(q_{H_1})
 +\operatorname{JS}_{(2/3,1/3)}(q_T,q_{H_1}).
 \label{eq:mixture-entropy}
\end{equation}
The first two terms measure variation within each source. The last measures disagreement between source distributions. In $(A,A\mid B)$ all the entropy comes from the last term. In $(A,B\mid A)$, the first term contributes $(2/3)\log 2$ and the last contributes the remainder. UCRA uses the sum. The two states therefore trigger the same action even though the evidence comes from different sources. Appendix~\ref{supp-sec:decision-background} relates this statistic to the value of an additional observation.

With three valid answers, the partitions $(3)$, $(2,1)$, and $(1,1,1)$ give normalized entropy $0$, approximately $0.57938$, and $1$. The frozen threshold $\tau=0.5$ therefore implements a semantic agreement test. Invalid or truncated answers independently trigger acquisition. Section~\ref{sec:result-robustness} explains how the choice of $n_T$ affects this threshold.

Structured answers in the present tasks admit canonical normalization and option parsing. The software also exposes a bidirectional-entailment clustering interface. Empirical conclusions here concern the canonical adapters, whose behavior can be inspected without a learned semantic judge.

\section{UCRA at Inference Time}\label{sec:ucra-method}
UCRA takes a question $x$, a target $T$ and two helpers $H_1,H_2$ assigned in advance. In the main configuration it makes three or four calls. Every model sees only the question and task instructions. The controller compares the final answers and keeps track of which model supplied each one.

\subsection{Decide Whether to Ask Helper 2}
The $n_T$ target calls and the single call to $H_1$ can run concurrently. A task adapter $\mathcal C$ normalizes option indices or mathematical expressions. For example, $1/2$, $0.5$ and $2/4$ form one answer class. Any invalid or truncated response triggers a call to $H_2$, even if the other answers agree. For $n_T=2$ and three valid answers, the decision uses Eq.~\ref{eq:entropy},
\begin{equation}
\pi(h)=
\begin{cases}
\textsc{return the shared answer}, & U(h)\leq 0.5,\\
\textsc{ask }H_2\textsc{ once}, & U(h)>0.5.
\end{cases}
\label{eq:policy}
\end{equation}
We froze the threshold on development data. Any nonnegative threshold below the entropy of a two-to-one split gives the same decisions here. The gate requires neither a correctness label nor a model's confidence in its own answer.

\subsection{Combine the Answers by Model}\label{sec:scoring}
After asking $H_2$, we apply the same adapter to its response $z_2$ and retain all valid answers, including the initial ones. If no answer is valid, we return an invalid prediction. If only one distinct valid answer remains, we return it. Otherwise we score each candidate as follows.

\paragraph{Count within each model.}
Let $q_m(a)$ be the fraction of model $m$'s valid responses that give answer $a$. Two copies of $A$ from the target give $q_T(A)=1$. A split between $A$ and $B$ gives $q_T(A)=q_T(B)=1/2$. Each helper with a valid response places all its mass on its answer. A model without a valid response contributes nothing.

\paragraph{Add weighted support across models.}
For $K\geq2$ distinct valid answers, UCRA returns the answer $a$ with the largest total support
\begin{equation}
S(a)=\sum_m q_m(a)\,v_m,\qquad
v_m=w_m\log\frac{r_m(K-1)}{1-r_m}.
\label{eq:source-support}
\end{equation}
The reliability $r_m$ measures how often a single response from model $m$ is correct. The weight $w_m$ adjusts for correlations between models' correctness indicators. Both are fixed before inference. The multiplier $v_m$ also depends on the observed number of candidates.

\paragraph{Why this score?}
Assume that when model $m$ errs, it assigns equal probability to each of the other $K-1$ classes. Its average log score for candidate $a$ is
\begin{equation}
\ell_m(a)=q_m(a)\log r_m+
(1-q_m(a))\log\frac{1-r_m}{K-1}.
\label{eq:likelihood}
\end{equation}
Removing the term common to all candidates from $\sum_m w_m\ell_m(a)$ gives Eq.~\ref{eq:source-support} and leaves the winner unchanged. The equal-error assumption is an approximation. Errors may concentrate on a few specific alternatives.

\paragraph{Fitting the weights.}
On each development dataset we estimate single-response accuracy and pairwise Pearson correlations of correctness indicators aligned by question and rollout index. We average each quantity equally over the four datasets other than the evaluation dataset. We clip $r_m$ to $[0.01,0.99]$ and the off-diagonal correlations to $[0,0.9]$. With these correlations and a unit diagonal in $R$, we set
\begin{equation}
\tilde w=\max\!\left(0.05,(R+0.05I)^{-1}\mathbf 1\right),
\qquad
w_m=\frac{3\tilde w_m}{\sum_j\tilde w_j}.
\label{eq:weights}
\end{equation}
The ridge stabilizes the inverse. The floor keeps weights positive. The factor 3 counts models, regardless of $n_T$. We retain the weights even if a source is absent. The inverse is motivated by generalized least squares~\cite{Aitken1936LeastSquares}. Its classical optimality result concerns continuous unbiased estimates. Here correctness correlations may also reflect shared question difficulty (Appendix~\ref{supp-sec:decision-background}).

\subsection{Worked Examples}\label{sec:worked-examples}
\begin{algorithm}[t]
\caption{UCRA for question $x$ with $n_T$ target samples}\label{alg:ucra}
\begin{algorithmic}[1]
\REQUIRE $n_T$, models $T,H_1,H_2$, adapter $\mathcal C$, frozen $r,w$
\STATE Ask $T$ for $n_T$ samples and $H_1$ for one, all with $x$
\STATE Normalize the initial answers using $\mathcal C$
\IF{all initial answers are valid and agree}
  \RETURN the shared answer
\ENDIF
\STATE Ask $H_2$ once with $x$ and normalize its answer using $\mathcal C$
\STATE Retain all valid answers and their sources
\STATE Let $K$ be the number of distinct retained answers
\IF{$K=0$}
  \RETURN invalid
\ELSIF{$K=1$}
  \RETURN the sole answer
\ENDIF
\STATE Compute each model's answer fractions $q_m$
\STATE Sum weighted support for each answer by Eq.~\ref{eq:source-support}
\RETURN the top answer, breaking ties by first appearance
\end{algorithmic}
\end{algorithm}

For the GPQA examples we use $n_T=2$ and Qwen3-14B as the target. The helpers are DeepSeek-R1-Distill-Qwen-14B and Phi-4-reasoning-plus. The initial answers $(A,A\mid B)$ have normalized entropy $0.579$, so Algorithm~\ref{alg:ucra} asks $H_2$. It replies $B$. With two distinct answers, $K=2$. The target puts unit mass on $A$. Using its frozen weight and reliability in Eq.~\ref{eq:source-support} gives
\[
 S(A)\approx0.9262\log(0.8616/0.1384)\approx1.69.
\]
The two helpers put unit mass on $B$, giving $S(B)\approx1.55+1.85=3.40$. UCRA returns $B$. In a tie, we use the first appearance of a class in the order of the target responses, then $H_1$, then $H_2$.

\paragraph{What would another target sample do?}
Two recorded GPQA Diamond questions share this pattern. On each, the offline control draws another $A$ from the target, leaving $q_T(A)=1$. With support of 1.69 for $A$ and 1.55 for $B$, the control returns $A$. The correct answer is $A$ on one question and $B$ on the other, after relabeling within each question. The two outcomes illustrate why we evaluate the choice of source across questions.

\paragraph{Can UCRA reject the new answer?}
In another GPQA replay the target splits between $A$ and $B$, the first helper gives $A$ and the second gives a new answer $C$. The gate sees the same entropy as before. Now $K=3$, so we recompute the multipliers in Eq.~\ref{eq:source-support}. The target splits its contribution equally, giving about 1.17 to each of $A$ and $B$. The first helper adds 2.26 to $A$, and the second contributes 2.57 to $C$. UCRA returns $A$ with support of 3.43. In this case $B$ was correct. The extra response supplies evidence for one candidate. The controller still decides among all of them.

\let\mainarraystretch\arraystretch
\renewcommand{\arraystretch}{1.2}
\section{Experimental Setup}
We evaluate UCRA against target continuation from identical initial answers. Separate controls start with no responses, vary the initial calls, or change how the acquired answers are combined.

\paragraph{Evaluation matrix.}
We evaluate each target on GSM8K (200 questions)~\cite{Cobbe2021GSM8K}, MATH-500 (100)~\cite{Hendrycks2021MATH,HuggingFaceH4MATH500}, AIME-2024 (30)~\cite{HuggingFaceH4AIME2024}, GPQA Diamond (198)~\cite{Rein2023GPQA}, and MMLU-Pro (600)~\cite{Wang2024MMLUPro}. We use the 8B and 14B variants of Qwen3~\cite{Yang2025Qwen3}, the 7B and 14B Qwen distillations of DeepSeek-R1~\cite{DeepSeekAI2025R1}, and Phi-4-reasoning-plus~\cite{Abdin2025PhiReasoning}. We take the first 100 MATH-500 examples in the released test order. For prompts, model settings and answer normalization, see Appendix~\ref{supp-supp:protocol}.

\begin{table}[t]
\caption{Fixed helper assignments for all five datasets. Q, D and P denote Qwen3, DeepSeek-R1-Distill-Qwen and Phi-4-reasoning-plus.}
\label{tab:helper-map}\centering\small
\begin{tabular*}{.94\columnwidth}{@{\extracolsep{\fill}}lll@{}}
\toprule Target & Helper-1 & Helper-2\\
\midrule Q-8B & D-7B & P-14B\\
D-7B & Q-8B & P-14B\\
Q-14B & D-14B & P-14B\\
D-14B & Q-14B & P-14B\\
P-14B & Q-14B & D-14B\\
\bottomrule
\end{tabular*}
\end{table}

\paragraph{Generation and answer semantics.}
For each model and question we generate eight responses at a model-specific temperature between 0.6 and 0.8 with top-$p=0.95$. UCRA observes only completed outputs and their semantic answer classes, never hidden states or reasoning features. Invalid or truncated responses consume tokens and trigger acquisition if they occur in the warm start. Final predictions with no valid answer count as incorrect.

\paragraph{Paired replay and source roles.}
Each policy can access only the cached responses it requests. The paired policies read the same first three answers in the same order, use the same gate and apply the same frozen scoring rule. For the target policy, we divide the estimated cost of a helper response by that of one target response. We round to the adjacent integers with probabilities chosen to preserve this ratio in expectation. Development data supply both cost estimates. In the observed replays this yields zero to three extra target samples, including zero on 360 of 7,220 triggers. Table~\ref{tab:helper-map} gives the fixed roles.

\begin{table*}[!t]
\caption{Policy comparisons across 25 dataset--target pairs. Costs include all calls. The first three rows share a stopping rule. The last two spend the entire budget on a single model, mixing adjacent sample counts to match mean TE cost in each pair. Intervals use paired resampling of questions.}
\label{tab:strong-model}\centering\small
\begin{tabular*}{\textwidth}{@{\extracolsep{\fill}}llrrrrr@{}}
\toprule
Starting point & Policy & Accuracy (\%) & Calls & Raw tokens & TE tokens & UCRA gain, pp [95\% CI]\\
\midrule
Three answers & \textbf{UCRA} & \textbf{84.220} & 3.289 & 21,913 & 23,672 & ---\\
 & Target continuation & 81.854 & 3.490 & 23,377 & 23,429 & $+2.366\ [1.209,3.675]$\\
 & Accept helper-2 directly & 81.966 & 3.289 & 21,913 & 23,672 & $+2.255\ [1.318,3.331]$\\
\midrule
No answers & Development-selected model & 82.519 & 3.236 & 18,460 & 23,672 & $+1.701\ [0.224,3.270]$\\
 & Fixed Phi-4 & 83.286 & 2.711 & 18,460 & 23,672 & $+0.934\ [-0.491,2.547]$\\
\bottomrule
\end{tabular*}

\end{table*}

\begin{figure*}[!t]
\centering
\resizebox{.99\textwidth}{!}{\begin{tikzpicture}[x=1cm,y=1cm,every node/.style={font=\sffamily\small,inner sep=.5pt}]
\definecolor{better}{HTML}{006D68}
\definecolor{worse}{HTML}{AF5027}
\foreach \x/\lab in {0/{(a) Accuracy difference (pp)},9.00/{(b) Relative TE cost difference (\%)}}{
 \begin{scope}[xshift=\x cm]
 \node[anchor=west,font=\sffamily\bfseries] at (0,4.23) {\lab};
 \foreach \n/\t in {0/Q-8B,1/D-7B,2/Q-14B,3/D-14B,4/P-14B}
   \node at (2.43+1.29*\n,3.68) {\t};
 \foreach \n/\t in {0/GSM8K,1/MATH-500,2/AIME,3/GPQA,4/MMLU-Pro}
   \node[anchor=east] at (1.66,3.10-.67*\n) {\t};
 \end{scope}}
\newcommand{\paircell}[5]{%
  \fill[#3!#4] (#1-.63,#2-.32) rectangle (#1+.63,#2+.32);
  \node[text=\ifnum#4>67 white\else black\fi] at (#1,#2) {$#5$};}
\paircell{2.43}{3.10}{worse}{9}{-0.70}
\paircell{3.72}{3.10}{better}{3}{+0.10}
\paircell{5.01}{3.10}{better}{4}{+0.20}
\paircell{6.30}{3.10}{better}{5}{+0.30}
\paircell{7.59}{3.10}{better}{10}{+0.80}
\paircell{2.43}{2.43}{better}{4}{+0.20}
\paircell{3.72}{2.43}{better}{17}{+1.40}
\paircell{5.01}{2.43}{worse}{8}{-0.60}
\paircell{6.30}{2.43}{better}{6}{+0.40}
\paircell{7.59}{2.43}{better}{0}{0.00}
\paircell{2.43}{1.76}{better}{94}{+8.67}
\paircell{3.72}{1.76}{better}{73}{+6.67}
\paircell{5.01}{1.76}{better}{80}{+7.33}
\paircell{6.30}{1.76}{better}{59}{+5.33}
\paircell{7.59}{1.76}{better}{9}{+0.67}
\paircell{2.43}{1.09}{better}{90}{+8.28}
\paircell{3.72}{1.09}{better}{49}{+4.44}
\paircell{5.01}{1.09}{better}{61}{+5.56}
\paircell{6.30}{1.09}{better}{37}{+3.33}
\paircell{7.59}{1.09}{worse}{37}{-3.33}
\paircell{2.43}{0.42}{better}{37}{+3.30}
\paircell{3.72}{0.42}{better}{32}{+2.83}
\paircell{5.01}{0.42}{better}{23}{+1.97}
\paircell{6.30}{0.42}{better}{27}{+2.37}
\paircell{7.59}{0.42}{worse}{6}{-0.37}
\paircell{11.43}{3.10}{better}{20}{-6.0}
\paircell{12.72}{3.10}{better}{12}{-3.2}
\paircell{14.01}{3.10}{better}{11}{-3.0}
\paircell{15.30}{3.10}{better}{6}{-1.2}
\paircell{16.59}{3.10}{better}{3}{-0.3}
\paircell{11.43}{2.43}{better}{27}{-8.2}
\paircell{12.72}{2.43}{better}{25}{-7.8}
\paircell{14.01}{2.43}{better}{17}{-5.1}
\paircell{15.30}{2.43}{better}{20}{-5.9}
\paircell{16.59}{2.43}{worse}{13}{+3.5}
\paircell{11.43}{1.76}{better}{20}{-6.1}
\paircell{12.72}{1.76}{better}{27}{-8.4}
\paircell{14.01}{1.76}{better}{15}{-4.3}
\paircell{15.30}{1.76}{better}{21}{-6.4}
\paircell{16.59}{1.76}{worse}{13}{+3.5}
\paircell{11.43}{1.09}{worse}{89}{+28.9}
\paircell{12.72}{1.09}{worse}{81}{+26.3}
\paircell{14.01}{1.09}{worse}{67}{+21.5}
\paircell{15.30}{1.09}{worse}{55}{+17.8}
\paircell{16.59}{1.09}{better}{28}{-8.6}
\paircell{11.43}{0.42}{worse}{24}{+7.2}
\paircell{12.72}{0.42}{worse}{14}{+4.0}
\paircell{14.01}{0.42}{worse}{24}{+7.2}
\paircell{15.30}{0.42}{worse}{21}{+6.3}
\paircell{16.59}{0.42}{better}{16}{-4.5}
\end{tikzpicture}}
\caption{Accuracy and cost of consulting the second helper relative to target continuation. Each position denotes the same dataset and target in both panels (model abbreviations in Table~\ref{tab:helper-map}). Teal indicates higher accuracy or lower cost for UCRA, orange the reverse. Shading reflects magnitude within each panel. Costs use the target policy as the denominator.}
\Description{Two signed matrices show helper minus target accuracy in percentage points and relative token cost in percent. Accuracy rises in 20 cells. The four non-Phi targets gain accuracy on GPQA at higher cost, while all five AIME cells gain accuracy and four cost less.}
\label{fig:paired-cells}
\end{figure*}

\paragraph{Baselines.}
The frozen comparison includes Fixed-$N$, answer-entropy and agreement rules, Adaptive-Consistency~\cite{Aggarwal2023AdaptiveConsistency}, ESC~\cite{Li2024ESC}, CertaIndex~\cite{Fu2025CertaIndex}, CISC~\cite{Taubenfeld2025CISC}, and DICE-E. DICE-E is a constructed adaptive baseline that begins with three target samples, calls at most one helper under high normalized entropy, and may continue the target up to nine total calls. It has the highest macro accuracy among the frozen baselines. We additionally replay two recent target-only global budget allocators, Blend-ASC~\cite{Feng2026BlendASC} and UAB~\cite{Nguyen2026UAB}, using their published fixed settings and matching them to UCRA by expected calls or target-equivalent tokens. Because these two baselines were added after confirmatory labels had been inspected, we report them as secondary comparisons. Appendix~\ref{supp-supp:baselines} gives full operational definitions and matching rules.

\paragraph{Estimation and metrics.}
For each evaluation dataset we estimate reliability and dependence on the other four development datasets, weighting each equally. We then freeze these estimates. We report accuracy, calls, raw tokens, and target-equivalent (TE) tokens, which scale each source's generated tokens by its parameter count relative to the target. TE tokens serve as a compute proxy. For paired 95\% intervals we resample questions within each dataset 5,000 times. Each draw retains all five targets and all five rollout orders of the selected question. This accounts for repeated use of a question across policies and models.

\paragraph{Additional controls.}
We fixed the policy and baseline parameters before collecting the evaluation responses. The source comparison uses a post-hoc replay of that pool. We added the single-model and warm-start controls during author response, using the same cached answers. We replay 1,128 questions across five targets and five rollout orders (28,200 records). From scratch, we test fixed Phi-4 and the model with highest leave-one-dataset-out development reliability. In each cell, we mix adjacent sample counts to match UCRA's mean TE cost using observed token counts alone. Intervals condition on these mixture weights.\footnote{Reference implementation at \url{https://github.com/liu-ming-hua/UCRA}.}

\section{Results}\label{sec:results}

\subsection{Changing the Source of the Next Response}\label{sec:result-source-value}
UCRA reaches 84.22\% macro accuracy versus 81.85\% for target continuation (Table~\ref{tab:strong-model}). The 2.37-point gain (95\% CI $[1.21,3.68]$) includes questions where both policies stop. Weighting questions equally gives 1.92 points (95\% CI $[1.28,2.58]$).

\paragraph{Matching calls instead of estimated cost.}
The same gate can also allocate exactly one additional response on every trigger. Querying the target under this rule gives 82.010\% at 21,224 TE tokens, compared with UCRA's 84.220\% at 23,672. Both average 3.289 calls. The 2.21-point difference answers a separate question because identical call counts allow a larger gap in token cost.

\paragraph{Where the average comes from.}
UCRA improves accuracy in 20 of 25 pairs, ties in one and trails in four (Figure~\ref{fig:paired-cells}). Gains range from $-3.33$ points for Phi-4 on GPQA to $+8.67$ for Qwen3-8B on AIME (30 questions).

Mean TE cost rises 1.04\% (23,672 versus 23,429 tokens), with marked variation across tasks. On AIME, UCRA improves accuracy for all five targets and costs less for four. On GPQA, the four non-Phi targets gain accuracy at 17.8--28.9\% higher cost. For Phi-4 on GPQA, continued sampling achieves 69.90\% against UCRA's 66.57\%.

\begin{figure}[!t]
\centering
\resizebox{\columnwidth}{!}{\begin{tikzpicture}[x=1cm,y=1cm,every node/.style={font=\sffamily\small,inner sep=.6pt}]
\definecolor{stateink}{HTML}{006D68}
\node[anchor=west,font=\sffamily\bfseries\small] at (0,3.74) {Warm answers};
\node[font=\sffamily\bfseries\small] at (4.68,3.74) {Helper gain (pp)};
\node[anchor=east,font=\sffamily\bfseries\small] at (8.37,3.74) {Replays};
\draw[black!40] (0,3.45)--(8.37,3.45);
\foreach \i in {0,5,10,15,20,25}{
 \draw[black!16] (2.48+.169*\i,.45)--(2.48+.169*\i,3.40);
 \node[anchor=north] at (2.48+.169*\i,.36) {$\i$};}
\draw[black!68] (2.48,.45)--(2.48,3.40);
\foreach \y/\lab/\n/\lo/\estimate/\hi in {3.0/{$A,A\mid B$}/{2,679}/2.17/6.46/10.74,2.24/{$A,B\mid A$ or $B$}/{2,268}/4.08/6.48/8.84,1.48/{$A,B\mid C$}/962/13.27/19.23/25.14,.72/Any invalid/{1,311}/.16/2.75/5.35}{
 \node[anchor=west] at (0,\y) {\lab};
 \node[anchor=east] at (8.37,\y) {\n};
 \draw[stateink, line width=1.1pt] (2.48+.169*\lo,\y)--(2.48+.169*\hi,\y);
 \draw[stateink] (2.48+.169*\lo,\y-.09)--(2.48+.169*\lo,\y+.09)
   (2.48+.169*\hi,\y-.09)--(2.48+.169*\hi,\y+.09);
 \fill[stateink] (2.48+.169*\estimate,\y) circle (2.4pt);}
\end{tikzpicture}}
\caption{Helper minus target accuracy among triggered replays. The first two letters are the target's answers and the last is the first helper's. In row two, the helper agrees with either target answer. Bars show paired 95\% intervals clustered by question.}
\Description{The helper gains 6.46 and 6.48 points for the two types of two-to-one split, 19.23 for three distinct valid answers and 2.75 for invalid states. All intervals are above zero.}
\label{fig:states}
\end{figure}
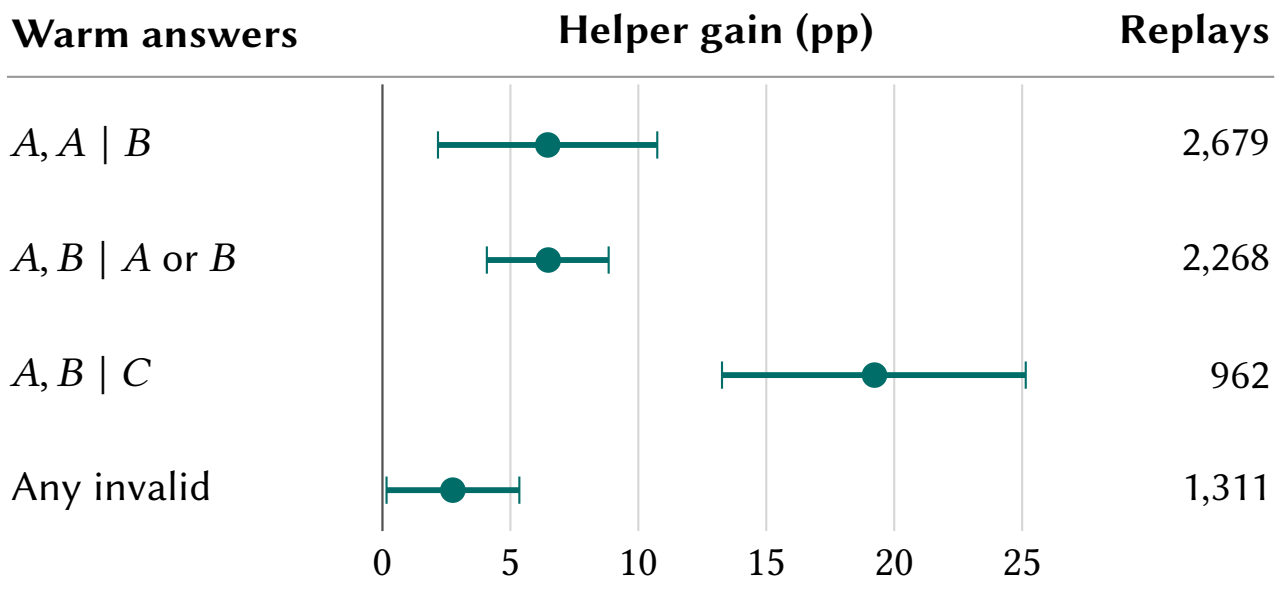

\begin{figure*}[t]
\centering
\resizebox{.98\textwidth}{!}{\begin{tikzpicture}[x=1cm,y=1cm,every node/.style={font=\sffamily\small,inner sep=2pt},
  comp/.style={draw=navy,fill=white,line width=.9pt},
  ucra/.style={fill=ocean,draw=ocean},
  accent/.style={text=ocean,font=\sffamily\bfseries\small}]
\definecolor{ocean}{HTML}{006D68}
\definecolor{navy}{HTML}{275888}
\foreach \off/\panel in {0/{(a) Spending the budget},8.90/{(b) Changing the gate or the scorer}}{
  \begin{scope}[xshift=\off cm]
    \node[anchor=west,font=\sffamily\bfseries] at (0.48,5.50) {\panel};
    \foreach \acc in {82,83,84}{
     \draw[black!17] (.57,1.55+1.28*\acc-104.96)--(8.09,1.55+1.28*\acc-104.96);
     \node[anchor=east] at (.54,1.55+1.28*\acc-104.96) {\acc};}
    \foreach \cost in {16,20,24,28,32}{
     \draw[black!12] (.57+.47*\cost-7.52,.93)--(.57+.47*\cost-7.52,4.98);
     \node[anchor=north] at (.57+.47*\cost-7.52,.89) {\cost};}
    \node at (4.33,.18) {TE tokens per question (thousands)};
    \draw[black!40] (.57,4.98)--(.57,.93)--(8.09,.93);
    \draw[ocean!55,densely dashed] (4.176,4.392)--(4.176,.93);
  \end{scope}}
\node[rotate=90] at (-.35,2.97) {Macro accuracy (\%)};
\begin{scope}[shift={(.57,1.55)},x=.47cm,y=1.28cm]
  \filldraw[ucra] (7.672,2.220) circle(3pt) node[above=1pt,accent] {UCRA};
  \foreach \x/\y/\lab/\pos in {.180/.754/{$2T$}/right,.804/1.722/{$1T+H_1$}/right,14.132/2.226/{$3T+H_1$}/below,7.429/-.146/{Target continuation}/right,9.696/.709/{DICE-E}/right}{
    \draw[comp] (\x,\y) circle(2.35pt) node[\pos=2pt] {\lab};}
  \foreach \y/\lab in {1.286/{Fixed Phi-4},.519/{Dev-selected model}}{
    \draw[navy,fill=navy] (7.672,\y) ++(0,2.8pt) -- ++(2.8pt,-2.8pt) -- ++(-2.8pt,-2.8pt) -- ++(-2.8pt,2.8pt) -- cycle;
    \node[anchor=east] at (7.40,\y) {\lab};}
\end{scope}
\begin{scope}[shift={(9.47,1.55)},x=.47cm,y=1.28cm,>=latex]
  \draw[navy,thick,->] (11.17,2.220)--(7.96,2.220);
  \draw[navy,thick,->] (11.17,.378)--(7.96,.378);
  \draw[navy,thin,->] (7.672,.51)--(7.672,2.09);
  \draw[navy,thin,->] (11.444,.51)--(11.444,2.09);
  \foreach \x/\y in {7.672/.378,11.444/.378,11.444/2.220}
    \draw[comp] (\x,\y) circle(2.5pt);
  \filldraw[ucra] (7.672,2.220) circle(3pt);
  \node[anchor=east] at (7.37,2.220) {Source-aware fusion};
  \node[anchor=east] at (7.37,.378) {Completion vote};
  \node[anchor=east,text=navy] at (7.4,1.30) {$+1.84$ pp};
  \node[accent,anchor=south] at (7.672,2.32) {UCRA};
  \node[anchor=south] at (11.95,2.32) {Always query};
  \node[anchor=east,text=navy] at (15.9,-.12) {Gate saves 13.75\% of TE cost};
\end{scope}
\end{tikzpicture}}
\caption{Where the budget goes. (a) Selected configurations on the same axes. Diamonds spend the whole budget on one model. $T$ counts target responses and $H_1$ denotes the first helper. (b) With the warm start fixed, moving left skips a redundant call, and moving up changes how the answers are combined. The dashed line marks UCRA's mean TE cost.}
\Description{The first panel compares UCRA with smaller and larger warm starts, single models, DICE-E and target continuation. The second panel crosses always calling or conditionally calling the second helper with two scoring rules. Stopping saves 13.75 percent of TE cost at either accuracy. Source-aware scoring adds 1.84 points under either gate.}
\label{fig:mechanisms}
\end{figure*}
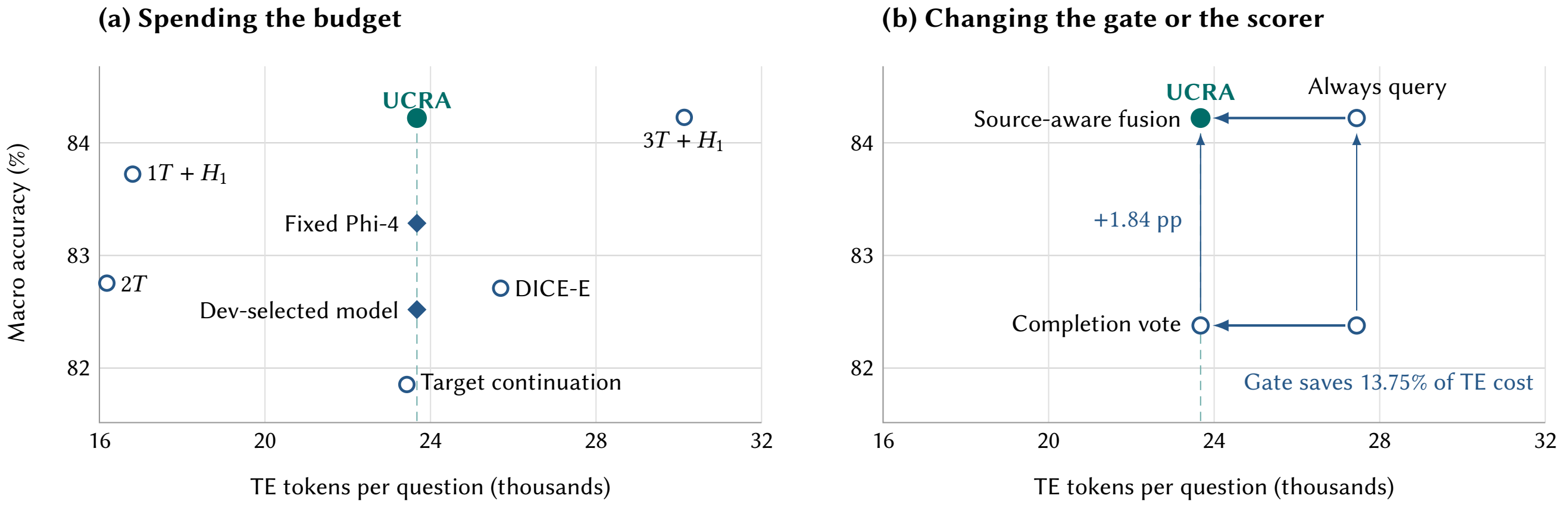

\paragraph{Which answers disagree?}
Of 28,200 replays, 20,980 end in valid unanimity. The 7,220 triggers include 1,311 invalid states (Figure~\ref{fig:states}). UCRA gains 6.46 points when only the first helper dissents ($A,A\mid B$), and 6.48 when the target splits and the first helper backs either answer. These patterns have identical entropy. The interval for the difference in gains, $[-4.47,4.41]$ points, leaves room for differences in either direction.

The largest gain occurs when all three valid answers differ. Of 962 replays, only the helper policy is correct in 247 and only the target policy in 62. This gives a 19.23-point gain ($[13.27,25.14]$) at 49,416 versus 45,187 TE tokens.

Across all triggers, the helper policy alone is correct in 1,060 replays and the target policy alone in 519. Dividing the net 541 wins by all 28,200 replays recovers the question-weighted gain of 1.92 points. The gate cannot identify which questions favor the target. These counts describe two policies under the same stopping rule, including the 360 triggers for which budget rounding yields no extra target response. Appendix~\ref{supp-sec:review-controls} gives joint outcomes and costs.

\begin{figure}[t]
\centering
\resizebox{\columnwidth}{!}{\begin{tikzpicture}[x=1cm,y=1cm,every node/.style={font=\sffamily\small,inner sep=0.5pt},
labeltext/.style={anchor=west},num/.style={anchor=east}]
\definecolor{pairedink}{HTML}{006D68}
\definecolor{singleink}{HTML}{275888}
\node[labeltext,font=\sffamily\bfseries\small] at (0,3.64) {Starting point and comparator};
\node[num,font=\sffamily\bfseries\small] at (8.40,3.64) {UCRA gain (pp)};
\draw[black!45] (0,3.39)--(8.4,3.39);
\begin{scope}[shift={(4.38,0)},x=.755cm]
\foreach \x in {-1,0,1,2,3,4}{
  \draw[black!13] (\x,.50)--(\x,3.30);
  \node[anchor=north] at (\x,.41) {$\x$};}
\draw[black!75,thin] (0,.50)--(0,3.30);
\foreach \y/\lo/\estimate/\hi/\col in {2.61/1.209/2.366/3.675/pairedink,1.29/.224/1.701/3.270/singleink,.72/-.491/.934/2.547/singleink}{
  \draw[\col,line width=1pt] (\lo,\y)--(\hi,\y);
  \draw[\col] (\lo,\y-.09)--(\lo,\y+.09) (\hi,\y-.09)--(\hi,\y+.09);
  \fill[\col] (\estimate,\y) circle (2.5pt);}
\end{scope}
\node[labeltext,text=pairedink,font=\sffamily\bfseries\small] at (0,3.08) {Same three answers};
\node[labeltext] at (.10,2.61) {Continue target};
\node[labeltext,text=singleink,font=\sffamily\bfseries\small] at (0,1.84) {From scratch};
\node[labeltext] at (.10,1.29) {Dev-selected model};
\node[labeltext] at (.10,.72) {Fixed Phi-4};
\foreach \y/\value in {2.61/2.37,1.29/1.70,.72/0.93}
  \node[num] at (8.40,\y) {$+\value$};
\end{tikzpicture}}
\caption{UCRA minus each comparator in percentage points (pp) of macro accuracy. Bars are paired 95\% intervals. The first comparison holds the initial answers fixed. The last two spend the entire budget on one model.}
\Description{Gains are 2.37 points against continuing the target, 1.70 against the development-selected model and 0.93 against fixed Phi-4. The interval for fixed Phi-4 includes zero.}
\label{fig:paired}
\end{figure}
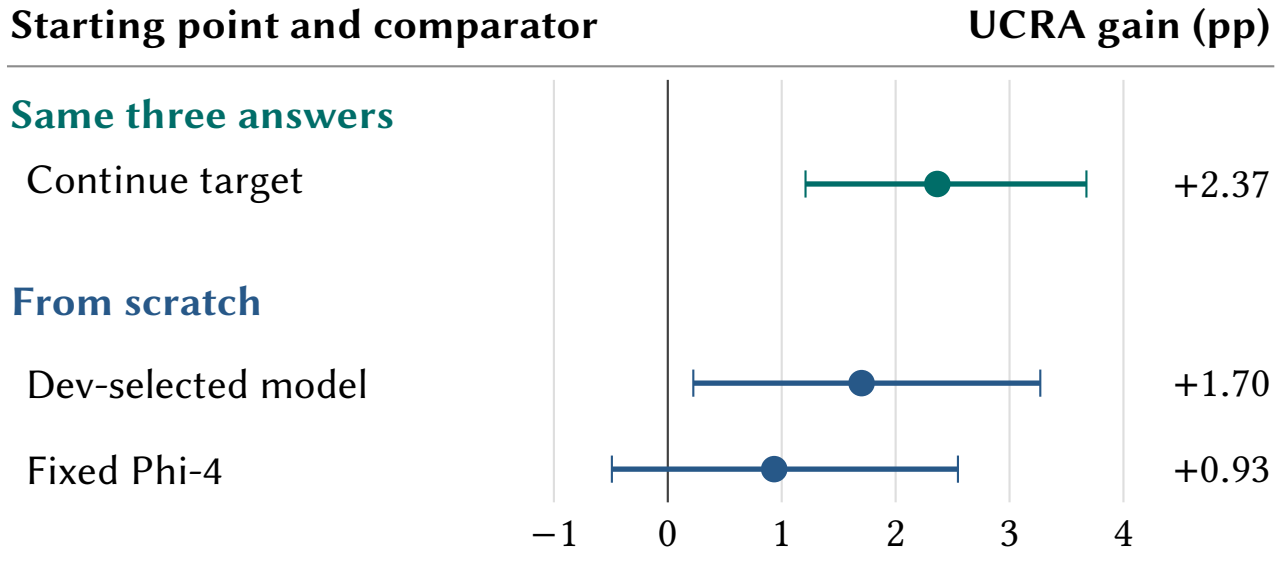

\subsection{Allocating the Budget from Scratch}\label{sec:result-main}
If no answers have been generated, a system could simply use its strongest available model. Leave-one-dataset-out development accuracy selects Phi-4 for four datasets and Qwen3-14B for GPQA. At matched mean TE cost, UCRA gains 1.70 points over this selection rule. For fixed Phi-4 the difference is 0.93 points, with a 95\% interval from $-0.49$ to $2.55$ (Figure~\ref{fig:paired}). Weighting by question count narrows the point differences to 0.924 ($[-0.015,1.867]$) and 0.251 ($[-0.680,1.188]$), respectively. The available evidence leaves open whether UCRA improves on using Phi-4 from the outset.

\paragraph{Fixed and adaptive baselines.}
Among the frozen baselines, DICE-E achieves the highest macro accuracy at 82.71\%, compared with 81.64\% for Adaptive-Consistency and 81.87\% for Fixed-8. UCRA gains 1.51 points over DICE-E (95\% CI $[0.65,2.53]$) while using 23,672 versus 25,696 TE tokens. It uses 51.1\% fewer TE tokens than Fixed-8. Among frozen alternatives that use no more TE tokens than UCRA, Adaptive-Consistency scores highest. UCRA gains 2.584 points ($[1.667,3.675]$) at 23,672 versus 22,449 TE tokens.

Table~\ref{tab:by-model} shows how the ordering changes with the target. The largest gain over DICE-E occurs for DeepSeek-R1-Distill-Qwen-7B, at 3.88 points. For Phi-4, Fixed-8 reaches 86.85\%, DICE-E 86.45\% and UCRA 84.52\%. Appendix~\ref{supp-sec:main-matrix-breakdown} gives the complete baseline costs and the averages by dataset and target.

\begin{table}[t]
\caption{Accuracy (\%) by target, averaging the five benchmarks. Entropy and Adaptive denote the target-only entropy rule and Adaptive-Consistency. The last row uses Phi-4 as target with Qwen3 and DeepSeek as helpers.}
\label{tab:by-model}\centering\small
\resizebox{\columnwidth}{!}{\begin{tabular}{lrrrrr}
\toprule
\rowcolor{gray!15}
Group & Fixed-8 & Entropy & Adaptive & DICE-E & UCRA \\
\midrule
Qwen3-8B & 82.04 & 81.57 & 81.91 & 81.80 & \cellcolor{blue!8}\textbf{83.91} \\
DS-R1-Qwen-7B & 76.60 & 75.50 & 75.87 & 79.41 & \cellcolor{blue!8}\textbf{83.29} \\
Qwen3-14B & 84.09 & 84.36 & 84.23 & 84.15 & \cellcolor{blue!8}\textbf{85.14} \\
DS-R1-Qwen-14B & 79.76 & 79.29 & 79.53 & 81.74 & \cellcolor{blue!8}\textbf{84.25} \\
Phi-4-R+ & \textbf{86.85} & 86.35 & 86.64 & 86.45 & \cellcolor{blue!8}84.52 \\
\bottomrule
\end{tabular}
}
\end{table}

\paragraph{Why both calls and tokens matter.}
On GPQA Diamond with DeepSeek-R1-Distill-Qwen-7B as target, UCRA improves on DICE-E by 9.70 points and makes fewer calls (3.64 versus 4.28). It nevertheless spends more TE tokens (43.3k versus 33.4k). A token from the 14B second helper counts twice as much as a target token. On AIME with DeepSeek-R1-Distill-Qwen-14B, UCRA gains 3.33 points and reduces both calls (3.45 versus 4.47) and TE tokens (46.5k versus 61.0k). These examples illustrate the cost accounting. The second estimate rests on only 30 questions.

Two target-only methods redistribute samples across questions. Blend-ASC and UAB reach 81.41\% and 80.28\% when matching expected calls, and 81.54\% and 80.61\% when matching expected TE tokens. Each target has at most eight cached responses per question, so these results describe the low-budget regime (Appendix~\ref{supp-sec:cached-supplement}).

\subsection{What Stopping and Fusion Contribute}\label{sec:result-mechanisms}
\paragraph{Stopping saves calls.}
Figure~\ref{fig:mechanisms}(b) varies the gate and scoring rule independently. Always querying helper-2 gives the same 84.22\% accuracy as UCRA. Stopping on agreement reduces calls from 4.000 to 3.289 and TE tokens from 27,444 to 23,672, saving 13.75\% of this proxy cost.

Equation~\ref{eq:source-support} explains the unchanged predictions. Suppose all three valid answers are $A$. Even if helper-2 supplies a different answer $B$, the target and first helper together outweigh it under all 25 sets of frozen parameters. Thus a dissenting helper cannot overturn valid unanimity in this configuration. This property depends on the fitted weights, and the unanimous answer can still be wrong. Appendix~\ref{supp-sec:gate-fusion-controls} gives the condition and its measured margins.

\paragraph{Fusion changes the answer.}
With the same calls, accepting helper-2's answer directly when queried yields 81.97\%, trailing UCRA by 2.255 points ($[1.318,3.331]$). Giving every completion one vote yields 82.38\%. Giving each source one vote raises this to 83.27\%, and weighting sources by reliability gives 84.00\%. Accounting for correctness correlations adds a further 0.218 points ($[0.081,0.372]$). Most of the 1.84-point gain over completion voting is already present before the correlation adjustment.

\begin{table}[t]
\caption{Scoring the same acquired responses. All four rules use 3.289 calls and 23,672 TE tokens on average. Intervals compare each rule with voting by completion.}
\label{tab:score-ladder}\centering\small
\begin{tabular*}{\columnwidth}{@{\extracolsep{\fill}}lrr@{}}
\toprule
Answer rule & Acc. (\%) & Gain, pp [95\% CI]\\
\midrule
Completion vote & 82.378 & ---\\
Equal-source vote & 83.268 & $0.89\ [0.48,1.31]$\\
Reliability only & 84.002 & $1.62\ [0.88,2.52]$\\
\textbf{UCRA} & \textbf{84.220} & $1.84\ [1.09,2.72]$\\
\bottomrule
\end{tabular*}
\end{table}

Table~\ref{tab:score-ladder} holds the evidence fixed at each step. The first change prevents repeated target samples from receiving a separate vote each. The second gives more reliable models greater influence. The last adjusts for dependence. The gains in the table share a common reference, so they should not be added together.

\paragraph{Sensitivity to estimated weights.}
Refitting on bootstrap samples of half the development questions changes 0.91\% of predictions and reduces accuracy by 0.224 points on average. At one tenth of the original sample size the mean reduction grows to 0.422 points. Across full-size resamples, the mean standard deviation of the estimated correctness correlations is 0.039, compared with 0.017 for reliabilities. These checks quantify sensitivity to sampling variation in the available calibration data. Appendix~\ref{supp-sec:parameter-sensitivity} reports the sensitivity of the fitted parameters and predictions.

\subsection{Warm Start and Helper Choice}\label{sec:result-robustness}
Changing $n_T$ affects the two panels of Figure~\ref{fig:method} differently. When all initial answers are valid, the target supplies $n_T/(n_T+1)$ of the responses used to compute entropy. In the final score, the target still contributes a single distribution $q_T$. Sampling it twice is the smallest configuration that can reveal disagreement within the target.

We vary $n_T$ from one to three while keeping one response from $H_1$ and stopping only on valid unanimity. With four valid responses, a three-to-one split has $U(h)\approx0.406$, so reusing 0.5 would stop on that disagreement. Figure~\ref{fig:mechanisms}(a) shows the cost of each configuration. Compared with $n_T=2$, starting with one response each from $T$ and $H_1$ saves 29.0\% of TE tokens at a cost of 0.499 percentage points ($[0.198,0.811]$). A third target response increases TE cost by 27.3\% for a change of just $+0.006$ points (Table~\ref{tab:warm-start}).

\begin{table}[t]
\caption{Warm-start cost and accuracy. $T$ denotes a target response, $H_1$ a first-helper response. Each variant stops on valid unanimity. The $2T$ variant skips helper-1, and swapping reuses the same two helper responses in reverse order.}
\label{tab:warm-start}\centering\small
\begin{tabular*}{\columnwidth}{@{\extracolsep{\fill}}lrr@{}}
\toprule
Warm start & Accuracy (\%) & TE tokens\\
\midrule
$1T+H_1$ & 83.722 & 16,804\\
$2T+H_1$ (\textbf{UCRA}) & 84.220 & 23,672\\
$3T+H_1$ & 84.226 & 30,132\\
$2T$ & 82.754 & 16,180\\
Swap helpers & 84.220 & 24,784\\
\bottomrule
\end{tabular*}

\end{table}

Querying helper-2 only on three-way disagreement or invalid responses gives 83.47\% at 20,707 TE tokens. Including two-to-one splits gains 0.75 points ($[0.10,1.35]$) at higher cost. Replacing helper-2 by the least reliable eligible model on development data gives 81.90\%. Selecting the model with the highest average correctness correlation with the warm sources gives 82.63\%. These replacements change model capability and cost along with correlation (Appendix~\ref{supp-sec:review-controls}).

\paragraph{Robustness to sample order.}
Across five rollout orders, UCRA ranges from 84.00\% to 84.48\% accuracy, versus 82.58\% to 82.90\% for DICE-E. A deterministic split of the same questions gives gains of 1.93 and 1.03 points over DICE-E. The second interval includes zero (Appendix~\ref{supp-sec:generalization-checks}).

\balance

\section{Discussion and Limitations}
\paragraph{What the paired design identifies.}
The two policies start from the same evidence and use the same fitted scoring rule. Extra target samples refine one source distribution, whereas a new helper contributes a separate weighted observation. The measured gain therefore depends on how the system counts evidence. A rule that assigns more total weight to the target as it accumulates samples could yield a different comparison.

In the first example in Section~\ref{sec:worked-examples}, the target and first helper support different answers. For the second helper to reverse the decision by agreeing with the first, the contributions in Eq.~\ref{eq:source-support} must satisfy $v_{H_1}<v_T<v_{H_1}+v_{H_2}$, ignoring ties. If $v_T$ exceeds the sum, the target keeps its lead even when both helpers disagree with it.

\paragraph{Unanimous errors.}
In 1,611 of the 20,980 unanimous replays, all three initial responses agree on an incorrect answer. Under the fitted weights, a single dissenting helper cannot rescue these cases. The guarantee in Section~\ref{sec:result-mechanisms} concerns the answer returned by this particular scorer. A system with a stronger helper, a different scoring rule or a second opportunity to gather evidence would need to check the condition again. This distinction matters if agreement is used to justify a high-confidence decision.

\paragraph{Which model to consult.}
For four targets the second helper is Phi-4. Its capability may explain some of the gain. The Phi-4 target on GPQA illustrates the reverse situation. Even the best observed replacement helper in that cell reaches only 67.27\%, below the target policy's 69.90\%. A controller that predicts when to retain the target would need to estimate the relative value of these actions from the initial answers.

\paragraph{Scope of the evidence.}
Models answer independently without debate. Their reliability estimates may shift across domains, and correlations may reflect shared question difficulty. The symmetric error model also treats all incorrect candidate classes alike. The bootstrap intervals measure question variation within five fixed datasets and models. The evaluation uses a fresh generation seed on previously seen benchmark items.

\paragraph{Transfer across tasks.}
Relative to DICE-E, UCRA gains 3.12 points on the multiple-choice datasets and 0.44 points on the mathematics datasets. The latter interval spans zero. On the separate two-target BBH check, the mean difference is close to zero and the direction reverses across targets (Appendix~\ref{supp-sec:generalization-checks}). The MuSR pilot tests same-model stopping only (Appendix~\ref{supp-sec:musr-transfer-pilot}). Neither study establishes that a particular helper order transfers reliably.

Structured answers also make the agreement test easier to audit. Replacing canonical normalization with exact string matching reduces macro accuracy from 84.22\% to 79.68\%. The difference comes from mathematical answers, where equivalent expressions can have different forms. In free text, merging distinct claims could stop acquisition too early, while splitting paraphrases could trigger unnecessary calls. Testing these errors would require annotated equivalence judgments and an evaluation of their downstream effects.

\paragraph{Cost in deployment.}
The paired budget uses estimates available before the next call. Matching a single model from scratch instead uses observed mean lengths to interpolate between two budgets. A deployed controller would have to predict those lengths. For example, on AIME Phi-4 uses 35,943 TE tokens under the development-based allocation, well below UCRA's observed 54,709 (Appendix~\ref{supp-sec:review-controls}).

If the three warm calls run concurrently, only a triggered helper call adds a sequential stage. Averaging equally across dataset--target pairs, 71.1\% of cases finish in one stage. Pooling all replays instead gives 20,980 of 28,200 (74.4\%). Stage counts describe the dependency between calls. Latency and price also depend on prompt processing, batching, model residency and hardware utilization.

\section{Conclusion}
UCRA tests agreement across initial responses and combines evidence by model after consulting a designated helper. With two target samples and one first-helper response, consulting a second helper on disagreement or invalid input improves macro accuracy by 2.37 points over spending a similar budget on the target. The largest gain occurs when all three initial answers differ. On unanimous answers, the fitted scorer makes another call redundant.

These findings concern systems that have already paid for several responses. A system starting from scratch can remain competitive by spending its budget on a single strong model. For systems with a choice after disagreement, a useful next step is to predict which questions favor continued target sampling using only the initial answers.

\begin{acks}
The authors thank the reviewers for their feedback and the open-source model and dataset communities for making this study possible.
\end{acks}

\clearpage
\nobalance
\let\arraystretch\mainarraystretch
\appendix
\section{Baseline Methods and Operational Definitions}
\label{supp-supp:baselines}
This section gives the comparison set and implementation choices needed to interpret the main-paper results. All policies are replayed on the same response pools and cannot access gold answers during action selection. The UCRA reference implementation is available at \url{https://github.com/liu-ming-hua/UCRA}. It contains executable semantic clustering, uncertainty gating, source-aware fusion, tests, configuration examples, and a CPU demonstration. The tests cover the three warm-start partitions, invalid-response acquisition, symbolic equivalence, mutual-entailment clustering, lazy helper acquisition, and source-aware fusion.

We adapt the following methods to a common pool of eight target responses per question. They include Adaptive-Consistency~\cite{Aggarwal2023AdaptiveConsistency}, ESC~\cite{Li2024ESC}, CertaIndex~\cite{Fu2025CertaIndex}, CISC~\cite{Taubenfeld2025CISC}, global self-consistency allocation (Blend-ASC)~\cite{Feng2026BlendASC}, and likelihood-based global allocation (UAB)~\cite{Nguyen2026UAB}. Multi-model debate and answer selection are discussed in the main Related Work; neither is an iterative debate implementation in our comparison.

\begin{table*}[t]
\caption{Evaluated baseline families, operational signal, and status. The text below describes the decision rules and thresholds.}\label{supp-tab:supp-baselines}\centering\small
\resizebox{0.94\textwidth}{!}{%
\begin{tabular}{p{0.18\textwidth}p{0.34\textwidth}p{0.27\textwidth}p{0.15\textwidth}}
\toprule
Method & Decision signal / operation & Main comparison role & Status \\
\midrule
Fixed-$N$ & Return majority after $N$ target rollouts ($N=3$ or $8$) & Uniform same-source compute & Frozen \\
Semantic entropy & Stop when normalized empirical semantic entropy is at most 0.5 after the minimum sample count & Uncertainty early-stop baseline & Frozen \\
Agreement & Stop when the leading answer share reaches the frozen agreement threshold & Agreement-only stopping & Frozen \\
Adaptive-Consistency & Adaptive sample stopping with the published consistency parameterization & Target-only sequential allocation & Frozen \\
ESC & Stop based on the stability of recent self-consistency estimates & Target-only early stopping & Frozen \\
CertaIndex & Compute $1-H/\log n$ over answer clusters at a four-response checkpoint; stop at a score of at least $0.7$, otherwise use the remaining budget & Target-only stopping & Frozen \\
CISC & Aggregate candidates using response-probability confidence at an eight-response budget & Confidence-weighted self-consistency & Frozen \\
DICE-E & Entropy-gated target sampling with at most one helper and a total budget of nine calls & Strong adaptive multi-source baseline & Frozen \\
Blend-ASC & Allocate target-only samples globally using its published batch-level rule & Same-source global budget & Post-confirmatory \\
UAB & Reallocate target-only samples using first-rollout token likelihood at $T=0.2$ & Likelihood-based global budget & Post-confirmatory \\
\midrule
Strongest/cheapest/random helper & Select helper by development reliability, target-equivalent cost, or random draw & Controls for helper strength/cost & Development or secondary analysis \\
Independent-Bayes / equal-source & Fuse sources by reliability under independence or equal weights & Ablates dependence correction & Ablation \\
Oracle action & Select the action with observed gold outcome and cost & Non-deployable upper bound only & Diagnostic \\
\bottomrule
\end{tabular}
}
\end{table*}

\paragraph{DICE-E.}
DICE-E is a strong operational baseline constructed for this study rather than a renamed published method. It begins with three target rollouts and computes normalized entropy over their semantic-answer weights. If entropy exceeds $0.5$, it acquires at most one helper response, assigns that response weight $2$, and then adds target rollouts while weighted entropy remains above the threshold, up to nine total calls. Its final prediction is the maximum-weight semantic class, with observation order breaking ties. DICE-E therefore combines entropy gating, one heterogeneous response, and a substantially larger target budget. Unlike UCRA, it neither begins from the two-target plus helper-1 state nor represents repeated target responses as one source distribution before reliability- and dependence-aware fusion.

\subsection{UCRA Components and Controlled Variants}
The name \emph{UCRA} refers to the complete acquisition-and-aggregation policy in the main paper, not to a family of separately claimed methods. Table~\ref{supp-tab:ucra-components} records the internal components and the controlled variants used to identify their roles. 

\begin{table*}[t]
\caption{Components of UCRA and the controlled variants used in the ablations.}
\label{supp-tab:ucra-components}\centering\small
\begin{tabular}{p{0.20\textwidth}p{0.45\textwidth}p{0.27\textwidth}}
\toprule
\rowcolor{gray!15}
Name & Operation & Experimental role \\
\midrule
Semantic-entropy gate & Compute entropy over the three warm-start semantic classes; stop at $U(h)\leq0.5$, otherwise acquire helper-2 & Avoid unnecessary acquisition \\
Source representation & Treat repeated target rollouts as one empirical source distribution and each helper as a separate source & Avoid counting correlated target completions as independent sources \\
Source-aware score & Combine class support with development-frozen source reliability and correctness-dependence weights & Select the final answer after acquisition \\
\midrule
Always-acquire control & Always query helper-2, then apply the same source-aware score & Isolate the gate's compute effect \\
Completion-majority control & Keep the same gate and responses but count every completion equally & Test the full aggregation change \\
Target-3 majority & Use the first three target rollouts and return their completion-level majority & Fixed low-cost target-only reference \\
Same-source target gate & Begin from two target responses and helper-1, but spend the triggered action on a third target rollout & Isolate next-source choice \\
Equal-source / reliability-only & Keep the same gate and responses while removing reliability or dependence terms & Attribute parts of the aggregation gain \\
\bottomrule
\end{tabular}
\end{table*}

We vary acquisition and aggregation separately. \emph{Equal-source fusion} gives the empirical target distribution and each helper one unit of source mass. \emph{Reliability-only fusion} additionally uses each source's frozen leave-one-dataset-out reliability but sets all dependence weights to one. Full UCRA uses the same acquired responses and reliabilities, then applies the frozen inverse-correlation evidence weights. Consequently, comparisons among these three rows alter only the fusion rule; Target-3 majority and the same-source target gate test different acquisition choices.

The main paper's frozen baselines use the following parameterization: the target-only semantic-entropy baseline has threshold 0.5 and minimum two samples; Agreement uses threshold 0.7 and minimum two samples; Adaptive-Consistency uses $\beta=0.8$; ESC uses a three-response window; CertaIndex computes $1-H/\log n$ at the four-response checkpoint and stops at a score of at least 0.7, otherwise consuming the remaining fixed budget; DICE-E uses entropy threshold 0.5, total budget nine, and helper weight 2.0. These implementations preserve the published decision signals within our common cached-response budget; they do not reproduce every original experimental setting. UCRA uses $0.5$ as its nominal development operating point on normalized three-response warm-start semantic entropy. For valid warm starts, the released code returns the cluster assignments and normalized entropy. This threshold is not uniquely identified by observed actions: all $\tau\in[0,0.579)$ induce the same action in this three-response design (proof below). CISC uses the Response Probability variant with temperatures fixed per dataset--model combination; helper order, reliability/dependence weights, and global-budget allocations are likewise frozen before the reported replay.

\paragraph{Exact threshold-equivalence result.} For three valid answers, the semantic-class count partitions are $(3)$, $(2,1)$, or $(1,1,1)$. With $p_a=n_a/3$, $H=-\sum_a p_a\log p_a$, and $U=H/\log3$, their normalized entropy values are $0$, $0.63651/\log3\approx0.57938$, and $1$. Thus, for any $0\leq\tau<0.57938$, $U>\tau$ if and only if the answers are not unanimous. Invalid or truncated warm-start responses are handled separately and always trigger helper-2. This exact enumeration explains why the explicitly computed $U$ at the nominal $\tau=0.5$ has the same binary action as a unanimity test in this bounded protocol.

Blend-ASC and UAB are evaluated only as post-confirmatory cached baselines. Published settings are held fixed; the two variants match UCRA either on average calls or on expected target-equivalent tokens, using cost-only response-length information without correctness-based allocation. These settings are compared on the available low-budget pool (at most eight cached target rollouts), not the larger sampling regime evaluated in some original work. Per-dataset outcomes and realized budget deviation are in Section~\ref{supp-supp:extended-results}.

\paragraph{Nearest uncertainty-triggered escalation baseline.} COLM 2024 Margin Sampling~\cite{Ramirez2024UncertaintyTwoTier} uses the margin between the top two first-position token probabilities from a single cheap-model generation to decide whether to call a larger model. This is not identical to our setting, which observes two target rollouts and one helper response, uses the nominal $0.5$ operating point on empirical semantic entropy, and may acquire a second heterogeneous helper before source-level fusion. With three valid warm-start responses, all thresholds in the derived interval are action-equivalent to unanimity. The confirmatory pools save only the selected-token log probability at each generated position, not the top-two first-position logits; a faithful Margin Sampling replay is therefore unavailable without new inference. The same-warm-start disagreement control tests the same action boundary with simple fusion, but should not be interpreted as a COLM baseline or head-to-head comparison.

\section{Datasets, Models, and Reproducibility Protocol}\label{supp-supp:protocol}
\subsection{Evaluation Data}
\begin{table}[t]
\caption{Main paired replay datasets and the separate MuSR cached-pool pilot. Counts and source splits define the frozen evaluation protocol.}\label{supp-tab:supp-datasets}\centering\small
\resizebox{\columnwidth}{!}{%
\begin{tabular}{lrrl}
\toprule
Dataset & Questions & Answer type & Source split \\
\midrule
GSM8K & 200 & numeric / free-form math & test \\
MATH-500 & 100 & symbolic / free-form math & test \\
AIME 2024 & 30 & numeric / free-form math & release train \\
GPQA Diamond & 198 & multiple choice & gpqa\_diamond \\
MMLU-Pro & 600 & multiple choice & test \\
MuSR exploratory pilot & 756 & multiple choice / narrative reasoning & cached benchmark pool \\
\bottomrule
\end{tabular}
}
\end{table}

The five main datasets contain 1,128 questions in 25 dataset--target-model combinations. The MuSR pilot is reported separately and uses two cached target models only. Numeric and mathematical outputs use the released deterministic answer normalizer. For multiple choice, parsed answers are mapped through a fixed seeded option layout. Invalid and truncated outputs count as incorrect and incur their observed token cost. Open-ended semantic equivalence is not evaluated.

The five main datasets are GSM8K~\cite{Cobbe2021GSM8K}, MATH-500~\cite{Hendrycks2021MATH,HuggingFaceH4MATH500}, AIME-2024~\cite{HuggingFaceH4AIME2024}, GPQA Diamond~\cite{Rein2023GPQA}, and MMLU-Pro~\cite{Wang2024MMLUPro}. We use the first 100 examples in the released MATH-500 test ordering without item shuffling. The separate exploratory multi-step narrative reasoning pilot uses MuSR~\cite{Sprague2024MuSR}.

\subsection{Models and Generation}
\begin{table}[t]
\caption{Open models used in the paired response pools. Decoding defaults are copied from versioned model configuration files.}\label{supp-tab:supp-models}\centering\small
\resizebox{\columnwidth}{!}{%
\begin{tabular}{lrrr}
\toprule
Model & Parameters & $T$ & Max new tokens \\
\midrule
Qwen3-8B & 8B & 0.7 & 4,096 \\
Qwen3-14B & 14B & 0.6 & 8,192 \\
DeepSeek-R1-Distill-Qwen-7B & 7B & 0.6 & 8,192 \\
DeepSeek-R1-Distill-Qwen-14B & 14B & 0.6 & 8,192 \\
Phi-4-reasoning-plus & 14B & 0.8 & 32,768 \\
\bottomrule
\end{tabular}
}
\end{table}

All use top-$p=0.95$; Phi-4 uses top-$k=50$. Each main-pool model/question pair has eight cached completions. The evaluation generation seed is 20260916. For replays we use order seeds 42 through 46. For zero-based question index $i$ and order seed $s$, the target shuffle uses $s+i$ and helper role $j$ uses $s+7919ji$. The first response of each shuffled helper pool is available to its assigned role. Model roles and helper mappings are fixed before confirmatory replay; they are not selected per question. One combination, AIME-2024 with Phi-4-reasoning-plus, has elevated truncation and is reported as a sensitivity case rather than silently removed.

\begin{table}[t]
\caption{Prespecified helper order. Helper-1 participates in the warm start; helper-2 is acquired only when the gate triggers.}
\label{supp-tab:supp-helper-map}\centering\small
\resizebox{\columnwidth}{!}{%
\begin{tabular}{lll}
\toprule
Target & Helper-1 & Helper-2 \\
\midrule
Qwen3-8B & DeepSeek-R1-Qwen-7B & Phi-4-reasoning-plus \\
DeepSeek-R1-Qwen-7B & Qwen3-8B & Phi-4-reasoning-plus \\
Qwen3-14B & DeepSeek-R1-Qwen-14B & Phi-4-reasoning-plus \\
DeepSeek-R1-Qwen-14B & Qwen3-14B & Phi-4-reasoning-plus \\
Phi-4-reasoning-plus & Qwen3-14B & DeepSeek-R1-Qwen-14B \\
\bottomrule
\end{tabular}}
\end{table}

The evaluated checkpoints are Qwen3~\cite{Yang2025Qwen3}, DeepSeek-R1 distillations~\cite{DeepSeekAI2025R1}, and Phi-4 reasoning~\cite{Abdin2025PhiReasoning}.

\subsection{Answer-generation Prompts}\label{supp-supp:generation-prompts}
We used a single user message and applied each checkpoint's native chat template; no separate system message or few-shot demonstration was added. Bracketed fields below are replaced by the benchmark instance. These are answer-generation prompts, not prompts supplied to an auxiliary judge or verifier.

\paragraph{Mathematical tasks (GSM8K, MATH-500, and AIME-2024).}
\begin{quote}\small\ttfamily
[QUESTION]\\
Solve the problem carefully. Put only the final answer in \textbackslash boxed\{\}.
\end{quote}

\paragraph{Multiple-choice tasks.}
All multiple-choice prompts end with the same question, option, and output block:
\begin{quote}\small\ttfamily
[DATASET-SPECIFIC INSTRUCTION]\\[2pt]
Question:\\
{[QUESTION]}\\[2pt]
Options:\\
A. [OPTION A]\\
B. [OPTION B]\\
\ldots\\[2pt]
Your final line must be exactly one JSON object in the form
\{``answer'': ``<LETTER>''\}. Replace <LETTER> with only the letter of the selected option.
\end{quote}
The dataset-specific instruction is:
\begin{itemize}
    \item \textbf{GPQA Diamond:} ``Solve this graduate-level science question carefully. Check the scientific assumptions and compare every option before committing.''
    \item \textbf{MMLU-Pro:} ``Solve this multiple-choice question carefully. Use step-by-step reasoning and compare all plausible options before committing.''
    \item \textbf{MuSR pilot:} ``Read the complete narrative and solve the multi-step reasoning question. Track all relevant constraints before comparing the options.'' The question field contains the complete narrative followed by the query.
\end{itemize}
Option letters refer to the displayed, deterministically permuted layout; parsing maps the selected letter back to the canonical option index before scoring. The permutation is fixed per question and shared by every compared policy, so policies never observe different option layouts.

\subsection{Frozen Calibration and Fusion}
For each development dataset, a model's reliability is its mean correctness across individual rollouts. For each model pair we align the binary correctness indicators by question and rollout index and compute their Pearson correlation. We average each estimate equally over the four datasets other than the evaluation dataset. We clip the resulting correlations to $[0,0.9]$ before constructing $R$ and the reliabilities to $[0.01,0.99]$ when scoring. Within each model we normalize the counts of valid answers to unit mass. A source without a valid answer contributes no term. Exact ties favor the first class observed in target, helper-1, helper-2 order. The correlation weights are obtained by solving $(R+0.05I)u=\mathbf1$, flooring each component at 0.05 and normalizing the weights to sum to the number of sources. Reliability and correlation parameters are frozen before the new generation seed. This replay uses the same benchmark items as earlier generation seeds; it is not an independent item-level test. Dataset-specific behavior is summarized by the parameter-sensitivity and fusion ablations in Section~\ref{supp-supp:extended-results}.

\subsection{Compute and Statistics}
Raw tokens are the sum of generated tokens, including invalid and truncated outputs. Target-equivalent tokens multiply each helper token by the helper-to-target parameter-count ratio and then sum across calls. This proxy excludes prefill, parallel batching, inter-model communication, throughput differences, and wall-clock latency; calls, raw tokens, and the proxy are all reported. Corrected main confidence intervals use 5,000 paired bootstrap replicates. We average the five rollout-order permutations within each dataset-question-target-model item, then resample question IDs within each dataset using one shared draw across the five fixed target models. Datasets are equally weighted for the macro estimand; question-count weighting is also reported. The intervals therefore condition on these fixed datasets and target models. Order permutations are repeated replays of the same items, not independent test sets.

Generation used Python 3.10, PyTorch 2.6.0, Transformers 4.57.6, and vLLM 0.8.5.

\section{Extended Results}\label{supp-supp:extended-results}
This section contains additional experiments that support interpretation but are not needed to understand the main method or its primary result. Unless stated otherwise, analyses replay existing cached trajectories and do not make new model calls.

\subsection{Main-matrix Breakdown}\label{supp-sec:main-matrix-breakdown}
Table~\ref{supp-tab:frozen-costs} reports all nine frozen baselines and UCRA. Table~\ref{supp-tab:supp-breakdown} gives averages by dataset and by target for five representative policies. Each dataset and each target carry equal weight in the overall mean.

\begin{table*}[t]
\caption{Frozen operating points across all 25 pairs. Raw tokens count generated tokens without model-size scaling. TE tokens express cost in target-model units.}
\label{supp-tab:frozen-costs}\centering\small
\begin{tabular}{lrrrr}
\toprule
\rowcolor{gray!15}
Method & Accuracy (\%) & Raw tokens & TE tokens & Calls \\
\midrule
Fixed-3 target & 79.979 & 18,132 & 18,132 & 3.000 \\
Adaptive-Consistency & 81.636 & 22,449 & 22,449 & 2.711 \\
Semantic Entropy-0.5 & 81.416 & 22,548 & 22,548 & 2.690 \\
Agreement-0.7 & 81.630 & 23,375 & 23,375 & 2.782 \\
\rowcolor{blue!8}\textbf{UCRA} & \textbf{84.220} & 21,913 & 23,672 & 3.289 \\
DICE-E & 82.709 & 25,630 & 25,696 & 3.533 \\
ESC-window-3 & 81.855 & 31,731 & 31,731 & 4.055 \\
CertaIndex & 81.858 & 35,884 & 35,884 & 4.963 \\
Fixed-8 target & 81.869 & 48,449 & 48,449 & 8.000 \\
CISC & 81.796 & 48,449 & 48,449 & 8.000 \\
\bottomrule
\end{tabular}

\end{table*}

\begin{table*}[t]
\caption{Accuracy (\%) by dataset and target model for representative frozen methods. Each cell averages over the other axis.}
\label{supp-tab:supp-breakdown}\centering\small
\begin{minipage}[t]{0.49\textwidth}
\centering
\textbf{(a) By dataset}\par\vspace{2pt}
\resizebox{\linewidth}{!}{\begin{tabular}{lrrrrr}
\toprule
\rowcolor{gray!15}
Group & Fixed-8 & Entropy & Adaptive & DICE-E & UCRA \\
\midrule
GSM8K & 95.14 & 94.88 & 94.96 & 95.72 & \cellcolor{blue!8}\textbf{96.40} \\
AIME-2024 & 81.47 & 80.80 & 80.93 & 82.67 & \cellcolor{blue!8}\textbf{83.47} \\
MATH-500 & 88.80 & 88.72 & 88.80 & \textbf{89.52} & \cellcolor{blue!8}89.36 \\
GPQA Diamond & 61.15 & 60.22 & 60.89 & 62.02 & \cellcolor{blue!8}\textbf{66.14} \\
MMLU-Pro & 82.79 & 82.46 & 82.60 & 83.62 & \cellcolor{blue!8}\textbf{85.73} \\
\bottomrule
\end{tabular}
}
\end{minipage}\hfill
\begin{minipage}[t]{0.49\textwidth}
\centering
\textbf{(b) By target model}\par\vspace{2pt}
\resizebox{\linewidth}{!}{\begin{tabular}{lrrrrr}
\toprule
\rowcolor{gray!15}
Group & Fixed-8 & Entropy & Adaptive & DICE-E & UCRA \\
\midrule
Qwen3-8B & 82.04 & 81.57 & 81.91 & 81.80 & \cellcolor{blue!8}\textbf{83.91} \\
DS-R1-Qwen-7B & 76.60 & 75.50 & 75.87 & 79.41 & \cellcolor{blue!8}\textbf{83.29} \\
Qwen3-14B & 84.09 & 84.36 & 84.23 & 84.15 & \cellcolor{blue!8}\textbf{85.14} \\
DS-R1-Qwen-14B & 79.76 & 79.29 & 79.53 & 81.74 & \cellcolor{blue!8}\textbf{84.25} \\
Phi-4-R+ & \textbf{86.85} & 86.35 & 86.64 & 86.45 & \cellcolor{blue!8}84.52 \\
\bottomrule
\end{tabular}
}
\end{minipage}
\end{table*}

\subsection{Post-confirmatory Cached Experiments}\label{supp-sec:cached-supplement}
We added two recent target-only allocation methods after inspecting the confirmatory labels. To avoid presenting these comparisons as preregistered evidence, we used their published fixed settings, prohibited label-based tuning, and report them separately here. All analyses replay the same cached trajectories on CPU and make no additional model calls.

\begin{table*}[t]
\caption{Post-confirmatory global-budget comparison over 25 dataset--model combinations. Left: accuracy, raw generated tokens, target-equivalent (TE) tokens, and calls for both budget-matching variants. Right: matched-call accuracy (\%) by dataset.}\label{supp-tab:global-budget}\centering\small
\begin{minipage}[t]{0.61\textwidth}
\centering
\resizebox{\linewidth}{!}{\begin{tabular}{lrrrr}
\toprule
\rowcolor{gray!15}
Method & Accuracy (\%) & Raw tokens & TE tokens & Calls \\
\midrule
UAB (call-matched) & 80.280 & 21,644 & 21,644 & 3.291 \\
UAB (token-matched) & 80.613 & 23,665 & 23,665 & 3.731 \\
\rowcolor{blue!8}\textbf{UCRA} & \textbf{84.220} & 21,913 & 23,672 & 3.289 \\
Blend-ASC (token-matched) & 81.536 & 23,874 & 23,874 & 3.314 \\
Blend-ASC (call-matched) & 81.411 & 24,413 & 24,413 & 3.291 \\
\bottomrule
\end{tabular}
}
\end{minipage}\hfill
\begin{minipage}[t]{0.37\textwidth}
\centering
\resizebox{\linewidth}{!}{\begin{tabular}{lrrr}
\toprule
\rowcolor{gray!15}
Dataset & UCRA & Blend-ASC & UAB \\
\midrule
GSM8K & \textbf{96.40} & 95.12 & 94.48 \\
AIME-2024 & \textbf{83.47} & 79.60 & 77.20 \\
MATH-500 & \textbf{89.36} & 88.80 & 88.20 \\
GPQA Diamond & \textbf{66.14} & 60.85 & 59.88 \\
MMLU-Pro & \textbf{85.73} & 82.69 & 81.64 \\
\bottomrule
\end{tabular}
}
\end{minipage}
\end{table*}

At essentially the same number of calls, UCRA exceeds Blend-ASC by 2.809 percentage points (corrected 95\% paired item-clustered CI $[1.824,3.893]$) and UAB by 3.941 points ($[3.043,4.946]$). UCRA leads both allocators on every dataset in Table~\ref{supp-tab:global-budget}. UAB is cheaper in target tokens, whereas Blend-ASC is slightly more expensive despite call matching. These results show that, in the cached low-budget regime of at most eight target rollouts, redistributing only same-source samples across questions does not reproduce the gain from acquiring cross-source evidence. They do not test the larger 64/128-sample regime emphasized by Blend-ASC.

At expected-token matching, UCRA reaches 84.220\% at 23,672 tokens; Blend-ASC 81.536\% at 23,874; UAB 80.613\% at 23,665. Paired gains are +2.685 points (95\% CI 1.724 to 3.735) and +3.608 (2.686 to 4.589). Averaging signed relative gaps across individual dataset--target pairs gives $+1.05\%$ and $+0.08\%$, respectively. The largest absolute gaps are 5.84\% and 2.27\%. The mean of the relative gaps differs from the relative gap between the reported macro costs. This matches expected tokens, not exact realized or online cost, because future response length is unknown.

The model-wise result is heterogeneous. UCRA leads both methods for four target models, but Blend-ASC reaches 86.70\% on Phi-4-reasoning-plus versus UCRA's 84.52\%. This exception is consistent with the limitation of a fixed helper mapping and prevents a universal-dominance claim.

\subsection{Cached Answer-format and External Checks}\label{supp-sec:generalization-checks}
Table~\ref{supp-tab:generalization-checks} separates answer formats on the frozen seed and adds a cached external task family. The gain over DICE-E is concentrated in multiple-choice tasks (+3.117 points; corrected item-clustered 95\% CI $[2.035,4.192]$). The free-form math gain is +0.440 points (CI $[-0.744,1.956]$), which includes zero. This split did not select the policy.

\begin{table}[t]
\caption{Cached answer-format and external checks. Accuracy is in percent. Differences are in percentage points and use unrounded accuracies. Intervals use question-clustered paired resampling, order-seed averaging, and shared question draws across the fixed targets. The frozen-seed slices reuse benchmark questions; BBH is post-confirmatory.}\label{supp-tab:generalization-checks}\centering\small
\resizebox{\columnwidth}{!}{\begin{tabular}{lrrr}
\toprule
\rowcolor{gray!15}
Setting & UCRA & DICE-E & $\Delta$ pp (95\% CI) \\
\midrule
Free-form math & 89.74 & 89.30 & $+0.440\ [-0.744,1.956]$ \\
Multiple choice & 75.94 & 72.82 & $+3.117\ [2.035,4.192]$ \\
BBH (2 targets) & 80.90 & 80.89 & $+0.007\ [-1.030,1.067]$ \\
\bottomrule
\end{tabular}
}
\end{table}

On BBH~\cite{Suzgun2023BBH}, UCRA and DICE-E are effectively tied (80.896\% versus 80.889\%), with a $+0.007$-point difference and a corrected item-clustered interval $[-1.030,+1.067]$. UCRA also costs more target-equivalent tokens (7,350 versus 5,417). More importantly, the direction reverses by target: UCRA is $+3.141$ points above DICE-E for DeepSeek-R1-Qwen-7B and $-3.126$ for Qwen3-8B. Thus the cached external check does not support a universal accuracy gain; it exposes target-dependent transfer of the fixed helper mapping.

\paragraph{Helper-map and answer-equivalence sensitivity.}
Exhausting all 12 ordered helper pairs per development combination gives 84.642\% for the fixed map, 84.256\% when its order is swapped, and 83.425\% for the uniform random-pair expectation. Leave-one-dataset-out selection reaches 84.764\%, whereas post-hoc best and worst mappings span 85.345\% and 81.327\%. The fixed map is in the top quartile for 68\% of combinations, but the range confirms that source choice is a material generalization variable.

\paragraph{Sensitivity to fitted source parameters.}\label{supp-sec:parameter-sensitivity}
We next bootstrap question IDs within every development dataset, refit the leave-one-dataset-out reliability and correctness-correlation estimates, and replay the frozen confirmation pool. Each row of Table~\ref{supp-tab:parameter-sensitivity} uses 100 paired calibration resamples; fractions change the number of sampled development questions before fitting. The brackets describe variation induced by calibration resampling, not uncertainty over new evaluation questions. Under full-size resampling, the mean bootstrap standard deviation across the 25 reliability parameters is 0.0169 (maximum 0.0198), versus 0.0389 (maximum 0.0530) across the 50 held-out-dataset correlation parameters; mean 95\% interval widths are 0.063 and 0.154, respectively. Correlations are therefore visibly less precisely estimated, consistent with their modest incremental effect in the fusion ablation. With half of the development items, accuracy decreases by 0.224 points on average and 99.09\% of final predictions agree with the full-data point estimate. At 10\%, the mean decrease grows to 0.422 points and the interval widens, exposing the expected small-calibration risk.

\begin{table*}[t]
\caption{Sensitivity to development-set size. Values are means and 2.5--97.5 percentiles over 100 question-level calibration bootstraps. Reliability and correlation MAE are measured against the full-data parameters; accuracy is evaluated on the unchanged frozen response pool.}
\label{supp-tab:parameter-sensitivity}\centering\small
\resizebox{0.94\textwidth}{!}{\begin{tabular}{lrrrr}
\toprule
\rowcolor{gray!15}
Calibration data & Accuracy & $\Delta$ vs. full & Prediction agreement & Reliability / correlation MAE \\
\midrule
10\%  & 83.798 [82.890, 84.377] & $-0.422$ [$-1.331$, $+0.157$] & 98.17\% & 0.045 / 0.139 \\
25\%  & 83.915 [83.284, 84.318] & $-0.305$ [$-0.937$, $+0.098$] & 98.72\% & 0.027 / 0.075 \\
50\%  & 83.997 [83.341, 84.258] & $-0.224$ [$-0.879$, $+0.038$] & 99.09\% & 0.019 / 0.045 \\
100\% & 84.081 [83.564, 84.247] & $-0.139$ [$-0.656$, $+0.027$] & 99.40\% & 0.014 / 0.031 \\
\midrule
\rowcolor{blue!8}
Full point estimate & 84.220 & --- & 100.00\% & 0 / 0 \\
\bottomrule
\end{tabular}
}
\end{table*}

Table~\ref{supp-tab:parameter-perturbation} independently perturbs every full-data reliability by Gaussian noise with standard deviation $\sigma_r$ and each raw correctness correlation by $\sigma_\rho$, clips them to their valid ranges, recomputes the inverse-dependence weights, and repeats the frozen replay 100 times. Small perturbations ($0.01/0.02$) change only 0.34\% of predictions and reduce accuracy by 0.074 points on average. Larger perturbations cause a gradual loss rather than catastrophic failure. Together, the two checks support local stability but not invariance under severe estimation error or domain shift.

\begin{table}[t]
\caption{Direct parameter perturbation. Values are means and 2.5--97.5 percentiles over 100 perturbations; $\Delta$ is in accuracy points relative to the full-data point estimate.}
\label{supp-tab:parameter-perturbation}\centering\small
\resizebox{\columnwidth}{!}{\begin{tabular}{lrrr}
\toprule
\rowcolor{gray!15}
Noise $\sigma_r/\sigma_\rho$ & Accuracy & $\Delta$ vs. full & Prediction agreement \\
\midrule
0.01 / 0.02 & 84.147 [83.864, 84.247] & $-0.074$ [$-0.357$, $+0.027$] & 99.66\% \\
0.03 / 0.06 & 83.765 [83.301, 84.137] & $-0.456$ [$-0.920$, $-0.083$] & 98.37\% \\
0.05 / 0.10 & 83.510 [82.813, 84.200] & $-0.710$ [$-1.407$, $-0.020$] & 97.35\% \\
\bottomrule
\end{tabular}
}
\end{table}

Finally, we keep all source parameters frozen and replace canonical answer equivalence with weaker surface rules. Accuracy falls from 84.220\% to 82.036\% under conservative cleanup and 79.676\% under strict string equality; multiple-choice accuracy is unchanged after mapping internal option indices back to displayed letters, so the loss comes from free-form mathematics. This deliberately pessimistic stress test is not a competing policy, but it shows that deterministic answer normalization is part of the present system boundary and that our evidence does not cover open-ended semantic answers.

\paragraph{Truncation sensitivity and source order.}
The AIME-2024--Phi-4 combination has a 19.58\% truncation rate. Excluding only this cell, without reselecting any policy, gives 84.229\% for UCRA, 81.164\% for Blend-ASC, and 80.153\% for UAB. In separate cached source-selection analyses, strongest-first is slightly more accurate than the fixed order on development (84.688\% versus 84.549\%) and the secondary seed (84.731\% versus 84.326\%), but costs more target-equivalent tokens in both. UCRA should therefore be interpreted as a confirmed low-cost gate, not an optimal general router.

\paragraph{Helper strength versus independence.}
Across the 14 combinations where helper-1 is no more reliable than the target, UCRA improves over the same-source gate by 2.255 points; the gain is 2.153 points in the other 11 combinations. This split describes helper-1, which both policies observe, and cannot isolate the role of helper-2 strength. However, a post-hoc regression over 25 combinations is inconclusive: standardized reliability-gap and correlation-gap coefficients are $-0.136$ ($[-0.530,0.305]$) and $-0.170$ ($[-0.658,0.326]$). We therefore treat correlation as a design motivation and measured aggregate property, not as an identified per-instance causal effect.

\begin{figure*}[t]
\centering
\resizebox{0.78\textwidth}{!}{\begin{tikzpicture}[font=\scriptsize]
\node[anchor=south] at (0.540,3.180) {Q3-8B};
\node[anchor=south] at (1.620,3.180) {DS-7B};
\node[anchor=south] at (2.700,3.180) {Q3-14B};
\node[anchor=south] at (3.780,3.180) {DS-14B};
\node[anchor=south] at (4.860,3.180) {Phi-4};
\node[anchor=east] at (-0.08,2.790) {GSM8K};
\filldraw[fill=blue!85,draw=white] (0.000,2.480) rectangle ++(1.080,0.620);
\node[text=white] at (0.540,2.790) {+34.1};
\filldraw[fill=blue!58,draw=white] (1.080,2.480) rectangle ++(1.080,0.620);
\node[text=white] at (1.620,2.790) {+21.2};
\filldraw[fill=blue!85,draw=white] (2.160,2.480) rectangle ++(1.080,0.620);
\node[text=white] at (2.700,2.790) {+34.2};
\filldraw[fill=blue!35,draw=white] (3.240,2.480) rectangle ++(1.080,0.620);
\node[text=black] at (3.780,2.790) {+9.9};
\filldraw[fill=blue!68,draw=white] (4.320,2.480) rectangle ++(1.080,0.620);
\node[text=white] at (4.860,2.790) {+25.8};
\node[anchor=east] at (-0.08,2.170) {AIME-2024};
\filldraw[fill=blue!76,draw=white] (0.000,1.860) rectangle ++(1.080,0.620);
\node[text=white] at (0.540,2.170) {+29.9};
\filldraw[fill=blue!40,draw=white] (1.080,1.860) rectangle ++(1.080,0.620);
\node[text=black] at (1.620,2.170) {+12.3};
\filldraw[fill=blue!20,draw=white] (2.160,1.860) rectangle ++(1.080,0.620);
\node[text=black] at (2.700,2.170) {+2.3};
\filldraw[fill=blue!17,draw=white] (3.240,1.860) rectangle ++(1.080,0.620);
\node[text=black] at (3.780,2.170) {+0.8};
\filldraw[fill=blue!57,draw=white] (4.320,1.860) rectangle ++(1.080,0.620);
\node[text=white] at (4.860,2.170) {+20.7};
\node[anchor=east] at (-0.08,1.550) {MATH-500};
\filldraw[fill=blue!54,draw=white] (0.000,1.240) rectangle ++(1.080,0.620);
\node[text=black] at (0.540,1.550) {+18.9};
\filldraw[fill=blue!50,draw=white] (1.080,1.240) rectangle ++(1.080,0.620);
\node[text=black] at (1.620,1.550) {+17.3};
\filldraw[fill=blue!33,draw=white] (2.160,1.240) rectangle ++(1.080,0.620);
\node[text=black] at (2.700,1.550) {+8.8};
\filldraw[fill=blue!54,draw=white] (3.240,1.240) rectangle ++(1.080,0.620);
\node[text=black] at (3.780,1.550) {+18.9};
\filldraw[fill=blue!56,draw=white] (4.320,1.240) rectangle ++(1.080,0.620);
\node[text=white] at (4.860,1.550) {+20.3};
\node[anchor=east] at (-0.08,0.930) {GPQA Diamond};
\filldraw[fill=blue!68,draw=white] (0.000,0.620) rectangle ++(1.080,0.620);
\node[text=white] at (0.540,0.930) {+26.0};
\filldraw[fill=blue!24,draw=white] (1.080,0.620) rectangle ++(1.080,0.620);
\node[text=black] at (1.620,0.930) {+4.5};
\filldraw[fill=blue!57,draw=white] (2.160,0.620) rectangle ++(1.080,0.620);
\node[text=white] at (2.700,0.930) {+20.3};
\filldraw[fill=blue!22,draw=white] (3.240,0.620) rectangle ++(1.080,0.620);
\node[text=black] at (3.780,0.930) {+3.6};
\filldraw[fill=blue!31,draw=white] (4.320,0.620) rectangle ++(1.080,0.620);
\node[text=black] at (4.860,0.930) {+7.6};
\node[anchor=east] at (-0.08,0.310) {MMLU-Pro};
\filldraw[fill=blue!61,draw=white] (0.000,0.000) rectangle ++(1.080,0.620);
\node[text=white] at (0.540,0.310) {+22.5};
\filldraw[fill=blue!40,draw=white] (1.080,0.000) rectangle ++(1.080,0.620);
\node[text=black] at (1.620,0.310) {+12.1};
\filldraw[fill=blue!56,draw=white] (2.160,0.000) rectangle ++(1.080,0.620);
\node[text=white] at (2.700,0.310) {+19.9};
\filldraw[fill=blue!25,draw=white] (3.240,0.000) rectangle ++(1.080,0.620);
\node[text=black] at (3.780,0.310) {+4.8};
\filldraw[fill=blue!20,draw=white] (4.320,0.000) rectangle ++(1.080,0.620);
\node[text=black] at (4.860,0.310) {+2.5};
\end{tikzpicture}}
\caption{Descriptive same-model minus target--helper correctness-correlation gap (percentage points) by dataset and target model. This association is not a per-instance causal estimate or proof that correlation correction caused the fusion gain.}
\Description{A heatmap of five datasets by five target models. Blue cells indicate higher same-model than target-helper correctness correlation, and cell labels show the gap in percentage points.}
\label{supp-fig:correlation-gap}
\end{figure*}
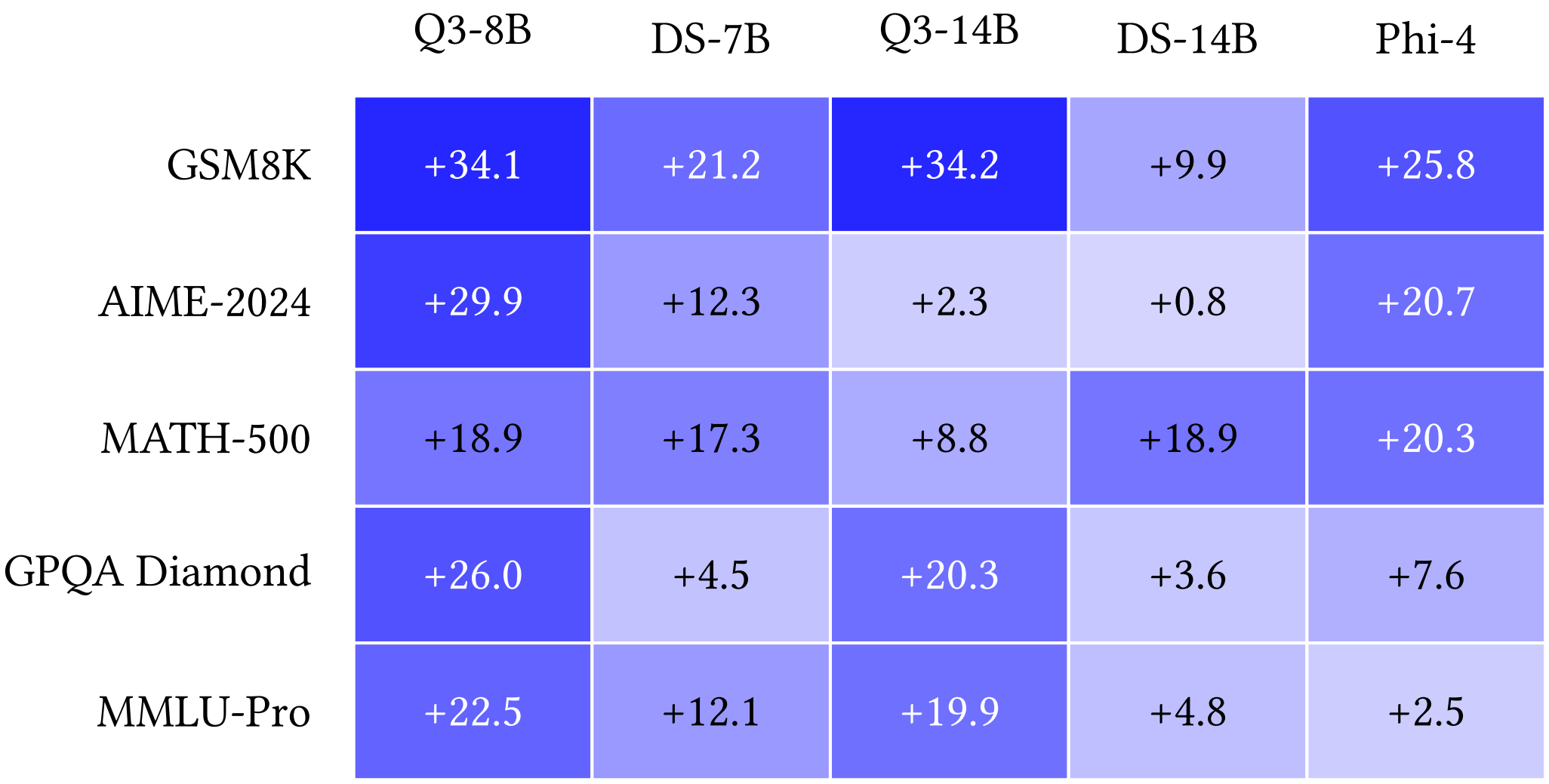

\paragraph{Uncertainty quality.}
Table~\ref{supp-tab:calibration} evaluates development-fitted cross-domain calibration on the frozen seed. The final UCRA score has lower Brier error and AURC than all three warm-state signals; its ECE is not uniformly best. At a development-selected 15\% risk target, confirmatory coverage is 95.54\% with 13.44\% selective risk. A 10\% target retains only 17.07\% overall, at 7.87\% risk. Thus uncertainty is useful for ranking, but the method does not provide broad low-risk coverage.

\begin{table}[t]
\caption{Cross-domain calibration on the frozen seed. Lower is better.}\label{supp-tab:calibration}\centering\small
\resizebox{\columnwidth}{!}{\begin{tabular}{lrrr}
\toprule
\rowcolor{gray!15}
Signal & ECE (\%) & Brier & AURC (\%) \\
\midrule
Warm composite score & 6.57 & 0.1162 & 10.32 \\
Warm vote fraction & 7.03 & 0.1139 & 10.39 \\
Warm entropy confidence & 7.91 & 0.1093 & 10.41 \\
Final UCRA score & 7.22 & 0.1073 & 8.96 \\
\bottomrule
\end{tabular}
}
\end{table}

\paragraph{Action and ordering robustness.}
In a separate single-response diagnostic, we compute entropy on the valid subset of the three warm answers. We divide by the log of the number of valid answers when at least two are present, use zero for one valid answer and one for none. The low, middle and high bins contain 21,868, 4,947 and 1,385 replays with scores $0$, approximately $0.579$ and $1$, respectively. Relative to the warm prediction, the macro percentages of errors corrected and correct answers lost after adding helper-2 are 0.13/0.10, 11.90/9.35 and 26.18/4.81 in the three bins. The corresponding net macro changes relative to the warm prediction are $+0.03$, $+2.55$ and $+21.38$ percentage points for one helper response, and $+0.09$, $-0.95$ and $+1.71$ for one target response. These are within-policy changes relative to the warm answer. The state analysis in Section~\ref{supp-sec:review-controls} compares two final policies with a variable number of extra target calls. The low and high bins include 888 and 423 replays with an invalid answer. These bins therefore differ from the policy states in Section~\ref{supp-sec:review-controls}, where invalid answers form their own group. Over five rollout orders, UCRA ranges from 84.000\% to 84.480\% (standard deviation 0.180 points). A deterministic question-hash split yields 84.056\% and 84.376\% on its two halves; the gain over DICE-E is 1.931 points ($[0.194,3.791]$) and 1.032 points ($[-0.530,2.626]$), respectively. These are post-hoc sensitivity subsets of the same benchmark items, not unseen-item confirmation.

\subsection{Matched-warm-start Gate and Fusion Controls}\label{supp-sec:gate-fusion-controls}
These controls were added after inspection of the frozen outcomes and are therefore post-confirmatory. They use the same cached pool, two target responses plus helper-1 warm start, fixed helper identities/order, and five order permutations; no model calls were made. On the three valid warm answers, the trigger tests whether more than one canonical class occurs. Any invalid answer also triggers helper-2. The simple fusion is a plain vote over valid completions with observed-order tie-breaking. The correlation-aware variant uses the frozen development reliability and dependence weights.

\paragraph{Expected-compute-matched source-choice replay.} We compared helper-2 acquisition against same-target continuation using the same target--target--helper-1 warm start, nominal $\tau=0.5$ semantic-entropy gate, rollout order, and frozen source-level composite score. On disagreement or an invalid response, the helper arm obtains one helper-2 response. The target arm obtains a stochastic integer number of extra target responses, with the floor/ceiling probability set by leave-one-dataset-out mean response lengths and model-size ratios from development pools. We round up with probability equal to the fractional part of the ratio, using a deterministic hash of the dataset, target, question ID and order seed. On the 7,220 triggered replays the target policy obtains zero, one, two or three additional responses on 360, 2,772, 3,196 and 892 occasions, respectively. All zero allocations occur with Phi-4 as target. Evaluation labels and lengths play no role in this allocation. This yields 84.220\% macro accuracy at 23,672 target-equivalent-token proxy units for helper acquisition and 81.854\% at 23,429 for target continuation. The paired question-clustered macro difference is +2.366 points (95\% CI $[1.209,3.675]$); the question-count-weighted difference is +1.918 ($[1.277,2.578]$). The realized macro token-proxy gap is +1.04\%, so we call the comparison approximately expected-compute matched, not exactly equal-cost. Helper acquisition is higher in 20/25 dataset--target cells; macro differences by dataset are +5.73 (AIME-2024), +3.66 (GPQA Diamond), +0.14 (GSM8K), +0.28 (MATH-500), and +2.02 (MMLU-Pro) points. By target, the difference is negative for Phi-4-reasoning-plus (-0.45 points) and positive for the other four targets. This is a post-confirmatory replay on the same benchmark items as prior generations; it is not a new independent-item test or a fully pre-registered confirmation.

\begin{table}[t]
\caption{Cached 2-by-2 gate/fusion controls. Accuracy is shown under equal-dataset macro and question-count weighting; TE is target-equivalent token cost.}\label{supp-tab:gate-fusion-controls}\centering\small
\resizebox{\columnwidth}{!}{\begin{tabular}{lrrrr}
\toprule
Policy & Macro acc. & Q-weighted acc. & TE tokens & Calls \\
\midrule
UCRA & 84.220 & 84.447 & 23,672 & 3.289 \\
Disagreement gate + simple majority & 82.378 & 82.702 & 23,672 & 3.289 \\
Always helper-2 + correlation-aware fusion & 84.220 & 84.447 & 27,444 & 4.000 \\
Always helper-2 + simple majority & 82.378 & 82.702 & 27,444 & 4.000 \\
\bottomrule
\end{tabular}
}
\end{table}

Holding correlation-aware fusion fixed, always requesting helper-2 leaves observed macro accuracy unchanged at 84.220\% but raises mean compute from 23,672 to 27,444 target-equivalent tokens (16.0\% relative to UCRA; equivalently, UCRA's gate saves 13.75\% of always-call compute). Holding the gate fixed, replacing correlation-aware source fusion with completion majority lowers macro accuracy by 1.842 points; the paired item-clustered 95\% interval for UCRA's gain is $[1.093,2.719]$. The same accuracy gap occurs when both always-call controls are compared. Thus the cached results attribute the observed accuracy difference to fusion and the observed cost difference to gating in this particular pool; they do not show that gating improves accuracy or that the decomposition generalizes to new tasks/models.

\paragraph{Why the gate preserves unanimous predictions.}
Suppose both target answers and the first helper answer are valid and equal to $A$. If helper-2 agrees or gives no valid answer, $A$ remains the sole candidate. A dissenting answer $B$ creates exactly two candidates. Write $r_m$ for the clipped reliability of model $m$ and define
\[
 v_m=w_m\log\frac{r_m}{1-r_m}.
\]
Since the target responses together carry one unit of source mass, the difference in scores is
\[
 S(A)-S(B)=v_0+v_1-v_2.
\]
Table~\ref{supp-tab:source-estimates} gives the estimates used in this check. The right-hand side is positive for all 25 frozen dataset--target parameter sets, ranging from 0.3614 to 1.9962. Thus even a dissenting second helper cannot change the selected class on these states. On every other state the gated and always-query policies collect the same responses. This establishes prediction equality for this scorer, fixed weights, canonical classes and one additional helper. It makes no assumption that unanimity is correct. Both policies miss 1,611 of the 20,980 unanimous replays.

\begin{table*}[t]
\caption{Frozen estimates and unanimity margins. Columns identify the evaluation dataset omitted during fitting. Q, D and P denote Qwen3, DeepSeek-R1-Distill-Qwen and Phi-4-reasoning-plus. Each entry in (c) is the score of the unanimous answer minus that of a dissenting helper answer. A positive margin guarantees that the extra answer cannot change the decision.}
\label{supp-tab:source-estimates}\centering\small
\begin{tabular}{lrrrrr}
\toprule
Held-out dataset & GSM8K & MATH-500 & AIME & GPQA & MMLU-Pro\\
\midrule
\multicolumn{6}{l}{\textit{(a) Single-response reliability}}\\
Q-8B & 0.7530 & 0.7796 & 0.8066 & 0.8458 & 0.7871\\
D-7B & 0.6532 & 0.6583 & 0.7362 & 0.7612 & 0.6982\\
Q-14B & 0.7781 & 0.8006 & 0.8217 & 0.8616 & 0.8080\\
D-14B & 0.7201 & 0.7360 & 0.7814 & 0.8184 & 0.7531\\
P-14B & 0.7859 & 0.8023 & 0.8285 & 0.8541 & 0.8097\\
\midrule
\multicolumn{6}{l}{\textit{(b) Pairwise correctness correlation}}\\
Q-8B and D-7B & 0.5344 & 0.4703 & 0.5245 & 0.5476 & 0.5096\\
Q-8B and Q-14B & 0.6980 & 0.6709 & 0.7196 & 0.7332 & 0.7020\\
D-7B and Q-14B & 0.5266 & 0.4605 & 0.5135 & 0.5394 & 0.5082\\
Q-8B and D-14B & 0.5772 & 0.5090 & 0.5457 & 0.5636 & 0.5156\\
D-7B and D-14B & 0.5684 & 0.4832 & 0.5291 & 0.5823 & 0.5448\\
Q-14B and D-14B & 0.6112 & 0.5278 & 0.5553 & 0.5775 & 0.5481\\
Q-8B and P-14B & 0.5313 & 0.4751 & 0.5073 & 0.5292 & 0.5014\\
D-7B and P-14B & 0.4908 & 0.3960 & 0.4548 & 0.5024 & 0.4816\\
Q-14B and P-14B & 0.5667 & 0.5203 & 0.5410 & 0.5665 & 0.5401\\
D-14B and P-14B & 0.5217 & 0.4381 & 0.4954 & 0.5209 & 0.4983\\
\midrule
\multicolumn{6}{l}{\textit{(c) Unanimity margin by target with the assigned helpers}}\\
Q-8B & 0.3614 & 0.3735 & 0.7097 & 0.9515 & 0.6344\\
D-7B & 0.3614 & 0.3735 & 0.7097 & 0.9515 & 0.6344\\
Q-14B & 0.6713 & 0.8199 & 1.0713 & 1.3907 & 0.9870\\
D-14B & 0.6713 & 0.8199 & 1.0713 & 1.3907 & 0.9870\\
P-14B & 1.5881 & 1.6405 & 1.7630 & 1.9962 & 1.7086\\
\bottomrule
\end{tabular}

\end{table*}

\paragraph{Holding calls fixed.}
We change only the aggregation rule on the responses collected by UCRA. Macro accuracy is 82.378\% for completion majority, 83.268\% for equal-source vote, 84.002\% for reliability-only, and 84.220\% for reliability-plus-correlation. Against completion majority, post-hoc paired item-clustered 95\% CIs are $[0.479,1.310]$, $[0.884,2.522]$, and $[1.093,2.719]$ points. Correlation adds +0.218 points over reliability-only (95\% CI $[0.081,0.372]$); the question-weighted increment is +0.188 (CI $[0.067,0.323]$). Intervals are unadjusted for multiple ablations. The full score beats completion majority in these pools, but correlation's increment is small and exploratory; this does not validate a general dependence model.

\begin{table}[t]
\caption{Same-gate fusion ladder on cached responses. Entries are macro accuracy; paired intervals compare with completion-level majority. All analyses are post-confirmatory.}\label{supp-tab:fusion-ladder}\centering\small
\resizebox{\columnwidth}{!}{\begin{tabular}{lrr}
\toprule
Fusion under the same UCRA gate & Macro accuracy (\%) & 95\% paired CI vs. majority \\
\midrule
Completion-level majority & 82.378 & -- \\
Equal-source vote & 83.268 & [+0.479, +1.310] \\
Reliability-only composite & 84.002 & [+0.884, +2.522] \\
Reliability + correlation composite (UCRA) & 84.220 & [+1.093, +2.719] \\
\bottomrule
\end{tabular}
}
\end{table}

\subsection{Controlled Dependence Check and Phi-4 Diagnosis}\label{supp-sec:dependence-phi4}
To isolate the behavior of inverse-covariance weighting, we simulate three equally reliable Gaussian evidence sources for a balanced binary label. All sources have unit error variance and identical signal $0.45$; sources 1 and 2 have error correlation $\rho$, while source 3 is independent. Exact GLS weights are $[1/(3+\rho),1/(3+\rho),(1+\rho)/(3+\rho)]$. Thus the experiment changes dependence while holding reliability and item distribution fixed. Table~\ref{supp-tab:synthetic-correlation-full} reports 300,000 paired trials per setting. The analytical Gaussian accuracies agree with the simulation to sampling error.

\begin{table}[t]
\caption{Synthetic dependence isolation. The interval is a paired normal interval for GLS minus equal-source correctness, in percentage points.}
\label{supp-tab:synthetic-correlation-full}\centering\small
\begin{tabular}{rrrrr}
\toprule
$\rho$ & Equal & GLS & $\Delta$ & 95\% CI \\
\midrule
0.00 & 78.265 & 78.265 & 0.000 & $[0.000,0.000]$ \\
0.25 & 76.491 & 76.568 & 0.077 & $[0.019,0.135]$ \\
0.50 & 74.920 & 75.327 & 0.407 & $[0.329,0.486]$ \\
0.75 & 73.768 & 74.472 & 0.704 & $[0.611,0.797]$ \\
\bottomrule
\end{tabular}
\end{table}

This controlled result establishes only the standard GLS mechanism under a correctly specified covariance model. The benchmark fusion ladder remains the relevant empirical test, where correlation adds only 0.218 points over reliability-only scoring and the correctness correlations can still contain residual item-difficulty effects.

Table~\ref{supp-tab:phi4-failure} expands the target-specific failure noted in the main paper. Phi-4 uses Qwen3-14B followed by DeepSeek-R1-Qwen-14B as its fixed helpers. The helper-versus-target deficit is concentrated on GPQA Diamond rather than shared across all tasks. The high GPQA gate rate makes the mismatch consequential, but neither the cached contrast nor the fusion ladder identifies whether the cause is helper knowledge, answer dependence, or task-specific reliability shift.

\begin{table}[t]
\caption{Post-confirmatory Phi-4 source-choice diagnosis. Activation is the fraction of question--order replays that acquire an additional response.}
\label{supp-tab:phi4-failure}\centering\small
\resizebox{\columnwidth}{!}{\begin{tabular}{lrrrr}
\toprule
Dataset & Activation & Helper acc. & Target-cont. acc. & $\Delta$ pp \\
\midrule
AIME-2024 & 39.3\% & 84.00\% & 83.33\% & $+0.67$ \\
GPQA Diamond & 45.4\% & 66.57\% & 69.90\% & $-3.33$ \\
GSM8K & 8.9\% & 96.50\% & 95.70\% & $+0.80$ \\
MATH-500 & 11.8\% & 89.40\% & 89.40\% & $0.00$ \\
MMLU-Pro & 21.3\% & 86.13\% & 86.50\% & $-0.37$ \\
\bottomrule
\end{tabular}}
\end{table}

Both analyses make no model calls. Their role is diagnostic: the synthetic check isolates the standard inverse-covariance mechanism, while the Phi-4 breakdown exposes a concrete fixed-helper failure mode.

\subsection{Exploratory Task-family Pilot: MuSR}\label{supp-sec:musr-transfer-pilot}
To probe transfer beyond the main math, science, and knowledge-QA mix, we replayed the available 756-item MuSR multi-step narrative reasoning pools~\cite{Sprague2024MuSR}. The cached pool contains Qwen3-8B and DeepSeek-R1-Qwen-7B only; therefore, this experiment tests uncertainty-gated \emph{same-target continuation}, not UCRA's heterogeneous helper acquisition or source-level fusion. We compare majority over the first three rollouts, majority over all eight, and a fixed entropy gate that stops after three only when all answers are valid and unanimous; otherwise it consumes all eight. For three valid responses, the nominal $\tau=0.5$ is exactly this non-unanimity rule. The pool predates this analysis and its prior label-inspection history is unknown, so we classify this as an exploratory cached-pool pilot, not a held-out confirmation.

\begin{table}[t]
\caption{MuSR cached-pool pilot. Accuracy is macro-averaged over two fixed targets; token counts are raw generated tokens, not a hardware-cost measure.}
\label{supp-tab:musr-transfer-pilot}\centering\small
\begin{tabular}{lrrr}
\toprule
Policy & Accuracy (\%) & Calls & Raw tokens \\
\midrule
Fixed-3 & 59.431 & 3.000 & 5,606 \\
Fixed-8 & 60.437 & 8.000 & 14,945 \\
Entropy gate (3--8) & 60.384 & 4.779 & 9,466 \\
\bottomrule
\end{tabular}
\end{table}

Across both targets, the gate is +0.952 points over Fixed-3 (paired question-clustered 95\% CI $[+0.172,+1.720]$) and $-0.053$ points versus Fixed-8 (CI $[-0.159,+0.053]$). It uses 40.3\% fewer calls and 36.7\% fewer raw tokens than Fixed-8. Target-specific accuracy for Fixed-3 / Fixed-8 / gate is 63.677 / 64.312 / 64.153\% for Qwen3-8B and 55.185 / 56.561 / 56.614\% for DeepSeek-R1-Qwen-7B. Gate accuracy is close to Fixed-8 in murder-mystery, object-placement, and team-allocation subtasks (differences $-0.04$, $0.00$, and $-0.12$ points, respectively), though these small post-hoc strata are descriptive. This is suggestive evidence that the three-sample agreement gate can save same-model sampling cost on another multi-step reasoning dataset; it does not validate cross-source acquisition, and it cannot resolve the paper's broader novelty or generalization concerns.

\section{Additional Source and Design Controls}\label{supp-sec:review-controls}
These analyses were conducted during the author-response stage on the existing frozen-generation pools. They cover all 25 dataset--target combinations, 1,128 benchmark questions, and five order permutations per combination, giving 28,200 replay records. The original helper-versus-target evaluation was reproduced with identical per-replay answers, correctness, and costs before adding controls. We retain development-frozen source reliabilities and recompute dependence weights for substituted source sets from the same development correlations. The results are post-hoc analyses of already inspected benchmark outcomes.

\subsection{Single-Model Controls and Matching}
The strongest single model is selected by reliability estimated from the other four development datasets. This procedure selects Phi-4 for GSM8K, AIME, MATH-500, and MMLU-Pro, and Qwen3-14B for GPQA. Fixed Phi-4 provides a second directly specified baseline. Each single model answers from scratch and uses plurality voting over prefixes of one to eight cached responses, with observation order breaking ties.

For a cell with UCRA mean cost $c$, let $c_n\le c\le c_{n+1}$ be the mean costs of adjacent single-model prefixes. The cost-matching mixture uses prefix $n+1$ with probability $(c-c_n)/(c_{n+1}-c_n)$. We average its expected correctness per question rather than add randomization noise. The mixture uses evaluation token costs without consulting correctness. All 25 target costs fall within the available one-to-eight-prefix range. Its confidence intervals condition on the selected mixture weights and therefore quantify accuracy uncertainty for this offline comparison. Inference-time allocation based on development-only estimated costs is reported separately below.

\begin{table*}[t]
\caption{Additional strongest-model controls. Differences are UCRA minus the comparator in percentage points, with question-clustered 95\% intervals. Observed-cost mixtures match TE costs cell by cell. Development-budget variants use estimates from the other development datasets and incur a realized cost mismatch.}
\label{supp-tab:additional-strong}\centering\small
\begin{tabular}{lrrll}
\toprule
Comparator & Accuracy (\%) & TE tokens & Macro difference & Question-weighted difference\\
\midrule
Strongest, development budget & 81.628 & 15,887 & $2.592\ [0.958,4.368]$ & $0.943\ [0.011,1.869]$\\
Strongest, observed-cost mixture & 82.519 & 23,672 & $1.701\ [0.224,3.270]$ & $0.924\ [-0.015,1.867]$\\
Phi-4, development budget & 82.654 & 20,491 & $1.566\ [-0.028,3.469]$ & $0.043\ [-0.887,0.993]$\\
Phi-4, observed-cost mixture & 83.286 & 23,672 & $0.934\ [-0.491,2.547]$ & $0.251\ [-0.680,1.188]$\\
Accept helper-2 when queried & 81.966 & 23,672 & $2.255\ [1.318,3.331]$ & $0.972\ [0.589,1.376]$\\
\bottomrule
\end{tabular}
\end{table*}

The development-budget allocation uses leave-one-dataset-out mean generation lengths, model sizes, and warm-start trigger rates to estimate UCRA's cost, then assigns a single-model sample count by deterministic randomized rounding. Transfer of these cost estimates can be imperfect. For example, AIME's development-budget Phi-4 control spends 35,943 TE tokens versus UCRA's 54,709. We therefore keep these results separate from observed-cost matching.

In the helper-adoption control, the warm state, trigger, helper response, and all costs equal UCRA's. On acquisition, the control returns the valid helper-2 answer directly. An invalid helper answer is scored incorrect. This control measures the value of aggregating existing evidence under the same calls. It includes the benefit of handling invalid helper responses as well as resolving valid answer conflicts.

\subsection{Source-Resolved States}
We classify the warm state before acquisition into valid unanimity, $A,A\mid B$, $A,B\mid A$ or $B$, $A,B\mid C$, or any invalid response. The first two entries are ordered target answers and the third is helper-1. Table~\ref{supp-tab:source-outcomes} gives the two actions' joint outcomes. Additional target calls follow the original development-cost-matched allocation.

\begin{table*}[!t]
\caption{Paired outcomes and mean costs by warm state. The four joint outcome columns count replays. Questions may occur in more than one state across targets and orders. Costs include the warm start. Gain is the helper minus target accuracy difference in percentage points with a paired 95\% interval.}
\label{supp-tab:source-outcomes}\centering\small
\begin{tabular*}{\textwidth}{@{\extracolsep{\fill}}lrrrrrrrrr@{}}
\toprule
 & & & \multicolumn{4}{c}{Correct policy} & \multicolumn{2}{c}{TE tokens} & \\
\cmidrule(lr){4-7}\cmidrule(lr){8-9}
State & Questions & Replays & Both & Helper only & Target only & Neither & Helper & Target & Gain [95\% CI]\\
\midrule
Unanimous & 1,102 & 20,980 & 19,369 & 0 & 0 & 1,611 & 8,202 & 8,202 & $0.00\ [0.00,0.00]$\\
$A,A\mid B$ & 479 & 2,679 & 1,171 & 489 & 316 & 703 & 31,190 & 26,649 & $6.46\ [2.17,10.74]$\\
$A,B\mid A$ or $B$ & 511 & 2,268 & 1,221 & 223 & 76 & 748 & 34,427 & 31,073 & $6.48\ [4.08,8.84]$\\
$A,B\mid C$ & 261 & 962 & 241 & 247 & 62 & 412 & 49,416 & 45,187 & $19.23\ [13.27,25.14]$\\
Any invalid & 340 & 1,311 & 752 & 101 & 65 & 393 & 55,427 & 55,476 & $2.75\ [0.16,5.35]$\\
\bottomrule
\end{tabular*}
\end{table*}

We divide the difference between the helper-only and target-only counts by the number of replays in that row. Bootstrap replicates resample questions within datasets and keep every model and order for a selected question. The gain differs by $-0.02$ points between the two equal-entropy patterns, with interval $[-4.47,4.41]$. This interval allows differences in either direction. The budget rule uses development estimates for each dataset--target pair, so realized costs can differ within a state.

\paragraph{Worked examples in the main paper.}
All three GPQA Diamond examples use Qwen3-14B, DeepSeek-R1-Distill-Qwen-14B and Phi-4-reasoning-plus as $T,H_1,H_2$, respectively. Indices start at zero. In the first two examples we relabel the target's repeated answer $A$ and the helpers' answer $B$. Row 9 (order seed 42) uses 5,091, 5,206 and 4,261 initial tokens. An extra target response costs 4,951 tokens and $H_2$ costs 14,454, giving totals of 19,509 and 29,012. Row 12 (seed 46) uses 7,202, 6,956 and 6,251 tokens, followed by 7,088 or 14,170, giving totals of 27,497 and 34,579. All models here have the same nominal size, so raw and TE totals coincide. For row 54 (seed 45), the four answers in canonical option indices are $(2,0,2,3)$, relabeled $(A,B,A,C)$. The reference is option 0. We selected these cases after evaluation to illustrate the scoring rule.

\subsection{Warm-Start, Threshold, and Helper Controls}
Warm-start variants retain the all-valid-and-unanimous stopping rule. This holds the action predicate fixed when changing the number of responses. The original numerical threshold on entropy normalized by $\log n$ can induce a different predicate for other values of $n$, so the warm-start comparison does not retune an entropy threshold.

\begin{table}[t]
\caption{Threshold and real-helper replacements. Helper rankings use development data only. Correlation is averaged against target and helper-1. All controls acquire on invalid warm-start answers.}
\label{supp-tab:helper-threshold}\centering\small
\resizebox{\columnwidth}{!}{\begin{tabular}{lrr}
\toprule
Control & Accuracy (\%) & TE tokens\\
\midrule
UCRA & 84.220 & 23,672\\
Three-way disagreement or invalid & 83.470 & 20,707\\
Invalid only & 82.307 & 19,161\\
H2: highest reliability & 83.908 & 22,659\\
H2: lowest reliability & 81.904 & 21,045\\
H2: lowest correctness correlation & 84.126 & 23,420\\
H2: highest correctness correlation & 82.631 & 21,367\\
\bottomrule
\end{tabular}}
\end{table}

With three valid answers, thresholds in $[0,0.57938)$ induce the original decisions, thresholds from the exact two-class entropy through values below 1 acquire only on three distinct answers, and thresholds at least 1 stop on every valid state. Invalid responses follow the separate acquisition rule. The latter two controls give 83.470\% and 82.307\%, respectively.

Helper replacement fixes the target and helper-1 and considers every remaining model as helper-2. Each alternative therefore changes competence, generation cost, and dependence jointly. On Phi-4--GPQA, the original mapping achieves 66.57\%, the best observed replacement mapping achieves 67.27\%, and target continuation achieves 69.90\%. This cell illustrates why improving the mapping is a meaningful further task.

\subsection{Calls and Tokens in Two Benchmark Settings}
Table~\ref{supp-tab:setting-costs} gives the complete comparisons behind the two cost examples in the main paper. With the 7B target on GPQA Diamond, UCRA makes fewer calls than DICE-E but spends more TE tokens. With the 14B target on AIME, both costs decrease. The AIME results average over only 30 questions.

\begin{table*}[t]
\caption{Accuracy (\%), difference from DICE-E in percentage points ($\Delta$), mean TE tokens in thousands and mean calls for two dataset--target pairs. A dagger marks secondary budget-allocation controls. Subscripts C and T indicate matching by expected calls and expected TE tokens, respectively.}
\label{supp-tab:setting-costs}\centering\small
\resizebox{.99\textwidth}{!}{\begin{tabular}{lrrrrrrrr}
\toprule
\rowcolor{gray!15}
& \multicolumn{4}{c}{GPQA Diamond $\times$ DS-R1-Qwen-7B} & \multicolumn{4}{c}{AIME-2024 $\times$ DS-R1-Qwen-14B} \\
\cmidrule(lr){2-5}\cmidrule(lr){6-9}
\rowcolor{gray!8} Method & Acc. & $\Delta$ & TE tok. & Calls & Acc. & $\Delta$ & TE tok. & Calls \\
\midrule
Fixed-3 target & 47.98 & -6.26 & 21.2k & 3.00 & 74.67 & -5.33 & 34.2k & 3.00 \\
Semantic Entropy-0.5 & 48.18 & -6.06 & 30.0k & 3.78 & 76.67 & -3.33 & 52.6k & 3.78 \\
Adaptive-Consistency & 49.70 & -4.55 & 30.7k & 3.86 & 77.33 & -2.67 & 52.3k & 3.74 \\
Agreement-0.7 & 49.70 & -4.55 & 32.6k & 4.07 & 77.33 & -2.67 & 54.7k & 3.90 \\
ESC-window-3 & 50.71 & -3.54 & 45.2k & 5.83 & 78.00 & -2.00 & 69.9k & 5.25 \\
CertaIndex & 50.71 & -3.54 & 48.2k & 6.38 & 78.00 & -2.00 & 79.1k & 6.21 \\
Fixed-8 target & 50.71 & -3.54 & 56.0k & 8.00 & 78.00 & -2.00 & 92.4k & 8.00 \\
CISC & 50.00 & -4.24 & 56.0k & 8.00 & 80.00 & +0.00 & 92.4k & 8.00 \\
\rowcolor{orange!7}DICE-E & 54.24 & +0.00 & 33.4k & 4.28 & 80.00 & +0.00 & 61.0k & 4.47 \\
Blend-ASC$_{\mathrm C}$\textsuperscript{\textdagger} & 49.49 & -4.75 & 28.9k & 3.64 & 78.00 & -2.00 & 46.5k & 3.47 \\
UAB$_{\mathrm C}$\textsuperscript{\textdagger} & 47.17 & -7.07 & 27.1k & 3.64 & 74.67 & -5.33 & 40.0k & 3.47 \\
Blend-ASC$_{\mathrm T}$\textsuperscript{\textdagger} & 50.81 & -3.43 & 44.0k & 5.65 & 77.33 & -2.67 & 44.9k & 3.37 \\
UAB$_{\mathrm T}$\textsuperscript{\textdagger} & 50.30 & -3.94 & 43.3k & 6.07 & 75.33 & -4.67 & 46.5k & 4.03 \\
\rowcolor{blue!8}\textbf{UCRA} & \textbf{63.94} & \textbf{+9.70} & 43.3k & 3.64 & \textbf{83.33} & \textbf{+3.33} & 46.5k & 3.45 \\
\bottomrule
\end{tabular}
}
\end{table*}

\section{Decision-Theoretic and Mixture Background}\label{supp-sec:decision-background}
The statistical-decision motivation concerns the expected improvement in the final answer. For a utility $u$, a latent correct answer $A^*$, and observed history $h$, the ideal value is $V(h)=\max_d\mathbb E[u(d,A^*)\mid h]$. A source's net information value is
\[
\mathbb E_{Z_m\mid h}[V(h,Z_m)]-V(h)-\lambda c_m.
\]
This provides a conceptual comparison of source actions~\cite{Berger1985DecisionTheory,Blackwell1953Comparison}. The implemented UCRA policy uses its fixed agreement boundary and helper mapping.

For the target distribution $q_T$ and helper point mass $q_{H_1}$, define $p_h=(2q_T+q_{H_1})/3$. This mixture satisfies
\[
H(p_h)=\tfrac23 H(q_T)+\tfrac13 H(q_{H_1})
+\operatorname{JS}_{(2/3,1/3)}(q_T,q_{H_1}).
\]
This standard Jensen--Shannon identity~\cite{Lin1991Divergence} identifies within-source and between-source terms in the system-level empirical entropy. The gate uses their sum. It provides neither a calibrated posterior nor an identified epistemic/aleatoric decomposition.

For continuous unbiased estimates with covariance $\Sigma$, minimizing $w^\top\Sigma w$ subject to $\mathbf1^\top w=1$ yields
\[
w^*=\frac{\Sigma^{-1}\mathbf1}{\mathbf1^\top\Sigma^{-1}\mathbf1}.
\]
The Lagrange first-order condition $2\Sigma w=\lambda\mathbf1$ gives this result. It motivates the inverse-dependence pattern of classical GLS~\cite{Aitken1936LeastSquares}. UCRA applies a regularized, floored weighting to categorical source scores. Optimality of that implemented score does not follow from the continuous result.

\section{Exploratory Methods and Design Choices}
These exploratory pilots used development data, selected subsets or previously inspected seeds. Their scores cannot be compared directly with the main evaluation.

\paragraph{Estimating the value of another call.}
Bayesian DICE used estimated answer probabilities to request a response when the expected reduction in risk exceeded its cost. The best tested Bayes-VoC configuration reached 81.78\% accuracy at 20.68k compute tokens on the development matrix. DICE-E reached 83.27\% at 25.27k. Marginal and sequential value-of-computation estimators also considered how often an extra response corrected an error or overturned a correct answer. They depended on development frequencies. Additional low-entropy calls produced negligible or negative gains at comparable cost, and the most accurate setting required substantially more calls.

\paragraph{Selecting the helper.}
A dynamic variant (BCEA) used reliability, dependence and estimated generation cost to choose a helper. One development configuration reached 84.56\% at 22.83k compute tokens. Selecting the strongest helper first was slightly more accurate in the cached source-selection checks but cost more. A separate router scored prompts to estimate model expertise. It incurred extra prompt-processing cost without improving on the fixed gate at the tested budgets.

\paragraph{Verifying the answer.}
We trained a small model to rank candidate answers or veto a majority prediction. On 16,390 cached cases, reranking reached 83.716\% versus 83.728\% for Fixed-8 and required extra tokens. Pairwise verifiers and generative critiques also failed to show a reliable gain at the tested costs. We explored prefix consistency and answer--rationale alignment (AlignScore) but lack matched evaluations for quantitative comparison.

These pilots led us to study a fixed acquisition rule whose consequences could be measured from a common history. Predicting the best action for an individual question remains an open problem.

\subsection{Ethical Considerations}\label{supp-sec:ethical-considerations}
This study evaluates generated responses on established public reasoning benchmarks and does not involve human participants, personal-data collection, or interaction with deployed users. Benchmark and pretrained-model biases may nevertheless affect both source reliability and the conclusions drawn from it. UCRA's empirical uncertainty gate is not a calibrated safety guarantee and should not be used by itself for high-stakes decisions. The experiments also consume computational resources; token-based proxy costs do not measure energy use or environmental impact.

\subsection{AI-Assisted Research Disclosure}
OpenAI Codex assisted with design discussions, implementation, replay analysis, citation checks and editing. The original submission recorded GPT-5.6 from the runtime description. For the Findings revision, GPT-6-based Codex helped check the scoring argument, inspect cached answers, prepare data plots and edit the paper.

Earlier prompts requested cost-controlled source comparisons, paired replay, sensitivity checks and citation audits. One follow-up request, translated from Chinese, was \emph{Revise the main paper in light of this review and run the additional experiments you recommended (put them in the appendix).} Later requests concerned the contribution statement, comparison with the reviewed paper and preprint formatting. Complete early transcripts and exact build identifiers were not retained.

\balance
\bibliographystyle{ACM-Reference-Format}
\bibliography{references}
\end{document}